\documentclass{article}
\usepackage{iclr2027_conference,times}

\usepackage{amsmath,amsfonts,bm}

\def\eqref#1{equation~\ref{#1}}
\def\1{\bm{1}}

\DeclareMathAlphabet{\mathsfit}{\encodingdefault}{\sfdefault}{m}{sl}
\SetMathAlphabet{\mathsfit}{bold}{\encodingdefault}{\sfdefault}{bx}{n}

\usepackage{hyperref}
\usepackage{url}
\usepackage{graphicx}
\usepackage{booktabs}
\usepackage{array}
\usepackage{longtable}
\usepackage{multirow}
\usepackage{xcolor}

\makeatletter
\renewcommand\section{\@startsection{section}{1}{\z@}%
  {-2\baselineskip}{0.9\baselineskip}{\large\sc\raggedright}}
\renewcommand\subsection{\@startsection{subsection}{2}{\z@}%
  {-2\baselineskip}{0.6\baselineskip}{\normalsize\sc\raggedright}}
\renewcommand\subsubsection{\@startsection{subsubsection}{3}{\z@}%
  {-1.5\baselineskip}{0.5\baselineskip}{\normalsize\sc\raggedright}}
\makeatother
\newcommand{\num}[1]{#1}
\newcommand{\ec}[1]{\textsuperscript{\textsf{#1}}}

\usepackage{etoolbox}
\makeatletter
\patchcmd{\LT@output}{\copy\LT@foot\vss}{\copy\LT@foot\vfil}{}{}
\patchcmd{\LT@output}{\copy\LT@foot\vss}{\copy\LT@foot\vfil}{}{}
\renewcommand{\@maketitle}{%
  \begingroup\centering
  {\fontsize{15.5}{18}\selectfont\bfseries\@title\par}
  \vspace{10pt}
  {\large\@author\par}
  \vspace{4pt}
  {\small\textsuperscript{*}Corresponding author: Xuan Liang\par}
  \endgroup}
\makeatother
\renewenvironment{abstract}{\par\medskip\centerline{\large\scshape Abstract}
  \smallskip\noindent\ignorespaces}{\par\medskip}
\title{Feedforward Video Foundation Models Bind Objects\\
but Do Not Maintain Them Under Occlusion}
\author{Jiachen~Zhu\quad Yi-Wen~Chao\quad Zhengyu~Shao\quad Xiaolou~Li\quad Xuan~Liang\textsuperscript{*}}
\iclrfinalcopy
\hypersetup{
  pdftitle={Feedforward Video Foundation Models Bind Objects but Do Not Maintain Them Under Occlusion},
  pdfauthor={Jiachen Zhu, Yi-Wen Chao, Zhengyu Shao, Xiaolou Li, Xuan Liang},
  pdfsubject={Computer vision and video representation learning},
  pdfkeywords={object permanence, object binding, occlusion, video foundation models}
}
\begin{document}
\maketitle
\lhead{Preprint}
\begin{abstract}
When an object disappears behind an occluder, do video models continue to represent it in their
predictions? We distinguish object binding, measured by how selectively a model uses an object's past
to predict its future, from maintenance, measured by what the model predicts at the object's hidden
location. We remove one object's early tokens from the model's context and measure the resulting
prediction errors for each object. Both V-JEPA2 and CogVideoX show strong binding. Yet in our pilot
scenes, none of five video foundation models predicts features significantly more similar to the hidden
object than to the occluder at the hidden location. In a larger evaluation, V-JEPA2-H shows a positive
contrast, but the contrast is equally strong when we erase the object from the video. VideoSAUR, which
maintains a recurrent state for each object, scores higher than V-JEPA2-L on 59 of 62 shared clips.
Fine-tuning V-JEPA2 for occlusion completion improves occluded-object identification from 36.9\% to
52.2\% after eight epochs. However, across three model scales, 90--97\% of the gain in feature
similarity to the hidden object also occurs when that object was never present. These results show that
the tested feedforward models can use object-specific history for prediction while relying little on
that history to fill occluded regions.
\end{abstract}

\begin{center}
\begin{minipage}{\linewidth}
\makeatletter\def\@captype{figure}\makeatother
\centering
\includegraphics[width=0.94\linewidth]{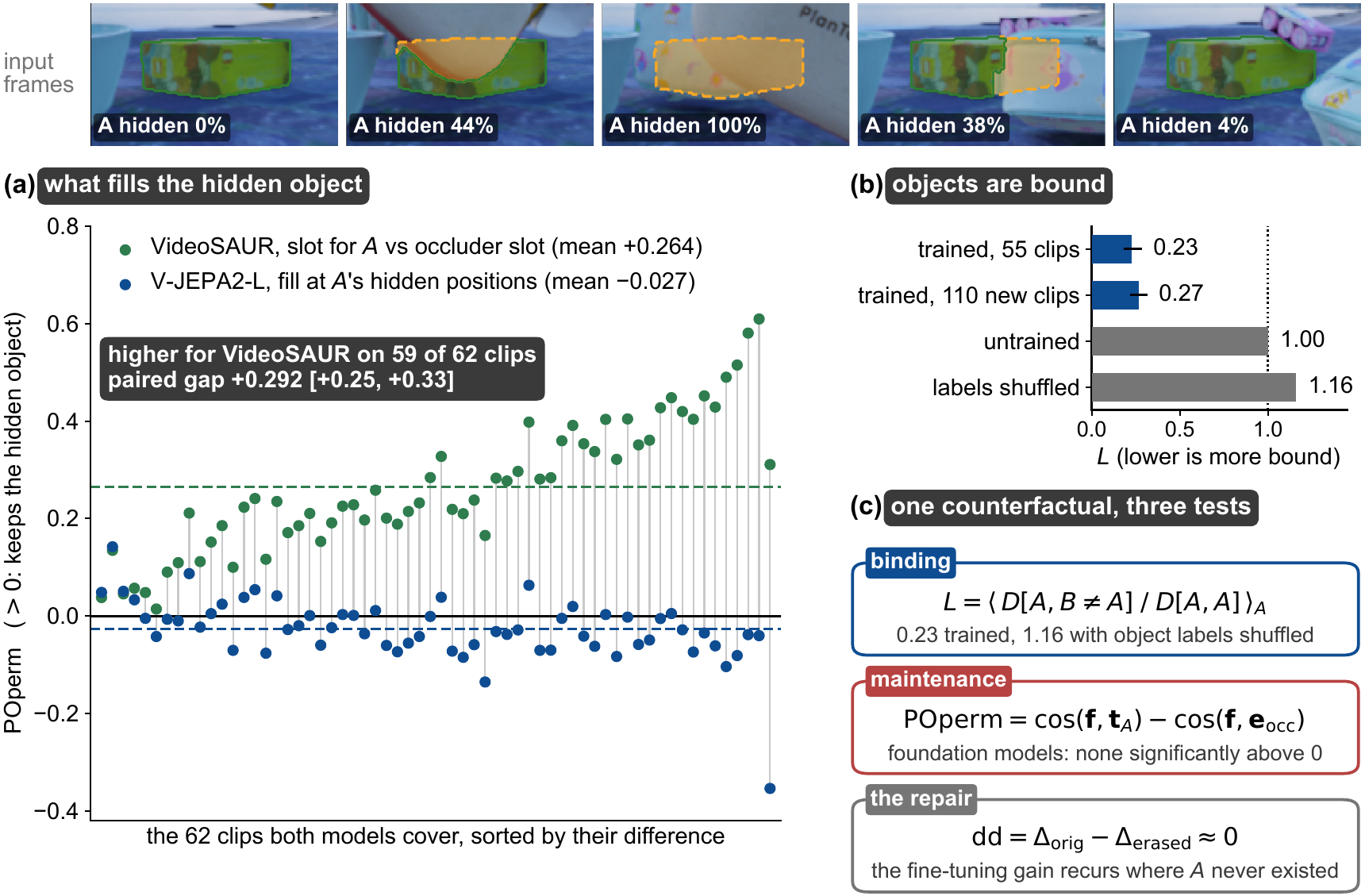}
\small\caption{\textbf{Binding and maintenance under occlusion in feedforward video models.}
\textbf{Top:} one occlusion event (MOVi-MC-AC); green, the visible part of object $A$; orange dashed, its
hidden extent. \textbf{(a)} On the 62 clips both models cover, V-JEPA2-L's fill at $A$'s hidden positions
is negative on average ($-0.027$) while VideoSAUR's slot for $A$ stays positive ($+0.264$), higher on 59 of
62 clips. Each model is read in its own space, and V-JEPA2-L's value here is before the calibration of
\S\ref{sec:permanence}. \textbf{(b)} The same predictor binds objects: deleting $A$'s history damages $A$'s
future far more than other objects' ($L{=}0.23$, against $1.00$ untrained and $1.16$ with labels shuffled).
\textbf{(c)} One context-removal counterfactual on a frozen model gives both readouts; the erased-history
counterfactual shows that occlusion fine-tuning installs a largely history-blind prior, not tracking.}
\label{fig:teaser}
\end{minipage}
\end{center}

\newpage
\section{Introduction}
\label{sec:intro}

Video foundation models are pretrained to predict or generate video at scale, and are increasingly described as world models \citep{ha2018world,assran2025vjepa2} whose representations capture intuitive physics such as object permanence \citep{garrido2025intuitive}. The evidence for object structure is mostly decoding: probes read object positions or physical categories out of frozen latents \citep{zhang2026worldmodels,liu2026probing}. Decodability establishes that the information is present in the representation. It leaves open the two questions that decide whether object structure is a property of the \emph{model} rather than of its features: whether the model's own prediction machinery uses that structure, and whether the structure survives occlusion, when the pixels supporting it are gone.

We answer both with one instrument (Figure~\ref{fig:teaser}c). Object $A$'s early-frame tokens are deleted from a frozen predictor's context; the predictor then predicts the late-frame tokens of every object, and we record how much each object's prediction degrades. The degradation matrix $D[A,B]$ gives a leakage ratio $L$, the damage to other objects' futures relative to $A$'s own: $L{=}0$ when deleting $A$ damages only $A$'s future, $L{\to}1$ when the damage is spread over the scene. The same counterfactual, applied to an occluded region instead of an object's history, asks what the predictor fills a hidden object's position with: the object it saw before (permanence), or the occluder now in front of it. Both are interventions on the frozen predictor's context rather than on the encoder: masking is applied
inside the predictor, so residual traces of $A$ survive in the retained tokens and $L$ measures how much the
prediction machinery's use of $A$ is confined to $A$, not how much $A$ is absent from the representation.

\textbf{Contributions.} \emph{An instrument.} We contribute a calibrated causal probe for object
binding (\S\ref{sec:method}): counterfactual context removal in prediction space, with a synthetic
oracle ($L{=}0$), untrained ($L{=}1.00$) and label-shuffle ($L{=}1.16$) endpoints, at $K{+}1$ forward
passes per clip, with nothing trained. \emph{A protocol.} We also contribute the erased-history counterfactual
(\S\ref{sec:fix}), a cheap and decisive test that any claim of learned object permanence should
pass, and which overturns our own. \emph{Findings.} Three, below, each carrying its evidence class:
\ec{R} replicated on fresh held-out scenes or across $\ge 3$ seeds, \ec{S} a single pass at the stated $n$, \ec{E} post-hoc analysis of an existing run.

\emph{Objects are bound, and the binding is learned} (\S\ref{sec:modularity}). The leakage ratio replicates at
$\num{0.267}$ on 110 fresh clips\ec{R}, survives locality and appearance controls, and generalizes
to real video and to diffusion.

\emph{Binding does not become permanence} (\S\ref{sec:permanence}). In none of five video foundation models spanning
predictive, diffusion and masked-autoencoding training does the prediction at a hidden object's position
favour that object\ec{S}, against $+\num{0.264}$ for the object-centric VideoSAUR read in its slot state, and the gap survives on the 62 clips both arms cover. An
occupant-swap counterfactual locates the mechanism: identity at an occluded position follows the
\emph{current} occupant and does not revert to the object whose history is byte-identical.

\emph{The obvious fix is a prior amplifier} (\S\ref{sec:fix}). Two epochs of occlusion-completion
fine-tuning turn held-out permanence positive ($-\num{0.024}\to+\num{0.070}\pm0.012$, 3 seeds) at no
binding cost this design resolves, and eight epochs lift identification
\num{.369}$\to$\num{.522}\ec{R}. An erased-history counterfactual then reproduces \num{90}--\num{97}\% of
the two-epoch fill-similarity gain where the object never existed. The fix is real on the task, its gain
history-conditional; on the permanence readout long occlusions stay broken.

\section{Related work}
\label{sec:related}

\paragraph{Object-centric learning.} Slot-based models build binding in by architecture and train slots
to compete for image regions, from images \citep{locatello2020object,seitzer2023dinosaur} through video \citep{kipf2022savi,singh2022steve,wu2023slotformer} and our control
\citep{zadaianchuk2023object}.

\paragraph{Video foundation models.} V-JEPA2 \citep{assran2025vjepa2} and its predecessor V-JEPA \citep{bardes2024vjepa}, CogVideoX \citep{yang2024cogvideox} and VideoMAE \citep{tong2022videomae} span predictive, diffusion and masked-autoencoding training. \citet{garrido2025intuitive} report $98\%$ zero-shot accuracy on IntPhys \citep{riochet2022intphys} for V-JEPA and near chance for pixel prediction; we report
no positive maintenance. A surprise readout of the same kind is also negative for our baseline on \emph{our}
scenes ($-\num{0.021}$, \S\ref{sec:fix}), and null once calibrated for how easy the compared scenes are to
predict (Table~\ref{tab:voe}). IntPhys scenes are
curated and low-clutter, ours cluttered, and POperm here falls only as severity grows, consistent with both
results. On the more complex IntPhys~2, V-JEPA2-H, one of the models we test, scores $57.5\%$ overall and
$59.6\%$/$57.4\%$ on permanence (fixed/moving camera) against $100\%$/$99.3\%$ for humans
\citep{bordes2025intphys2}. The model also differs (V-JEPA, V-JEPA2), and we did not run the interpolation that would
separate them.

\paragraph{Probing and causal analysis of frozen models.} Probes find physical structure in V-JEPA2 latents \citep{liu2026probing}; object-level
masking during training forces interaction-dependent prediction \citep{nam2026causal}; in small RL world
models, linear probes decode object positions and steering along them changes predictions
\citep{zhang2026worldmodels}. Outside vision, amnesic
probing removes a property and measures the behavioural cost \citep{elazar2021amnesic}, and the Othello
work reads out an emergent board state and intervenes on it \citep{li2023othello}. Our delta: post-hoc \emph{causal} counterfactuals in the prediction space of
frozen video models, per object, with calibrated endpoints, across paradigms.

\paragraph{Object permanence and intuitive physics.} Benchmarks from Physion \citep{bear2021physion} to IntPhys~2 \citep{bordes2025intphys2} and the video-generation evaluations of \citet{bansal2024videophy,bansal2025videophy2} score behaviour on curated scenarios; we score representations on ordinary occlusions and pair the negative
with an architecture that passes an analogous test. Supervised trackers \citep{tokmakov2021permanence} and amodal tracking
benchmarks \citep{hsieh2024taoamodal} target permanence directly; we ask whether a model trained only to
predict retains objects on its own. Concurrently, \citet{lu2026persistent} move the camera to intervene on
observability and find across 23 models that a target returning to view resumes the state it left in rather than
advancing its event, a behavioural test of generated video;
\citet{liu2026eventconditioned} find permanence-aligned structure, with mixed control specificity, in small
transition models including \emph{recurrent and state-space} ones, the class our scope leaves open.

\section{A calibrated counterfactual probe for object binding}
\label{sec:method}

\subsection{Counterfactual context removal in prediction space}

The probe deletes one object's past from the context of a frozen predictor and asks whether the prediction
changes mainly for that object's future or for every object's alike. A model that binds evidence to objects
shows the first pattern, and the leakage ratio $L$ below, the damage to the other objects' futures relative to
the damage to the ablated object's own, is low when it does. Formally, a frozen encoder maps a clip to tokens
$\mathcal{T}$, with token $i$ in time bin $t_i$, and a frozen predictor maps a set of context tokens to predictions
at target positions. Ground-truth segmentation assigns tokens to objects. With $c_o(i)$ the fraction of token
$i$'s patch-tubelet covered by object $o$, token $i$ belongs to $\mathrm{obj}(i)=\arg\max_{o} c_o(i)$ when
$\max_{o} c_o(i) \ge \tau = 0.5$ and to no object, $\mathrm{obj}(i)=\emptyset$, otherwise (Appendix~\ref{app:audit}).
We split the $T$ temporal token bins at $t^{*}=\lfloor T/2\rfloor$, so that
$\mathrm{early}(A)=\{i:\mathrm{obj}(i){=}A,\ t_i<t^{*}\}$ holds $A$'s past and $\mathrm{late}(A)$, its complement in $A$,
holds its future. The context $\mathcal{C}=\{i:t_i<t^{*}\}$ is the whole first half, background included.
Ablating $A$ removes $\mathrm{early}(A)$ from it, and the targets are the late tokens of the $K$ objects present in
both halves. The damage matrix and the leakage ratio are then
\begin{align*}
D[A,B] \;&=\; \frac{1}{|\mathrm{late}(B)|}\sum_{i \in \mathrm{late}(B)}
              \mathrm{dist}\big(\mathrm{pred}(\mathcal{C}\setminus \mathrm{early}(A))_i,\;
              \mathrm{pred}(\mathcal{C})_i\big), \\[4pt]
L \;&=\; \frac{1}{K}\sum_{A}\frac{\mathrm{mean}_{B \ne A} D[A,B]}{D[A,A]},
\end{align*}
where $\mathrm{dist}$ is cosine distance. A relative-$L_2$ distance gives the same ordering (per-clip Spearman \num{0.93}, Appendix~\ref{app:metric}). Because $L{=}1$ means that deleting $A$'s past damages every object equally, it is a no-selectivity reference rather than an upper bound, and the difference form $\mathrm{SI}=D[A,A]-\mathrm{mean}_{B\ne A}D[A,B]$ agrees with $L$ in sign everywhere.

\textbf{Cost.} The probe needs one baseline forward pass plus one per ablated object, that is $K{+}1$ encoder--predictor passes per clip, under \texttt{no\_grad}, on the released checkpoint. Nothing is trained and no parameter is fitted, so $L$ can be computed for a new model from a handful of annotated clips. For the permanence readout we logged wall-clock time, and both arms of the calibration of \S\ref{sec:permanence} on all 56 pilot clips took 54\,s (V-JEPA2-L) to 106\,s (V-JEPA2-g) on one RTX 5090. POperm also needs amodal masks, which synthetic corpora supply and which we obtain on real video by pasting occluders.

\subsection{The permanence readout}

The permanence readout asks what the predictor places where a hidden object $A$ sits behind an occluder. We
mask those positions, let the predictor fill them from the rest of the clip, and compare the fill with $A$ and
with the occluder that is visible there. Amodal masks give $A$'s full extent even where it is hidden. With
$M_A$ the tokens whose patch-tubelet $A$'s amodal mask covers by more than $0.3$,
$\mathrm{vis}(A)=\{i\in M_A:\mathrm{obj}(i)=A\}$ holds the positions where $A$ is seen and
$\mathrm{occ}(A)=\{i\in M_A:\mathrm{obj}(i)\notin\{A,\emptyset\}\}$ the positions where $A$ is present but another
object is seen, both pooled over the clip. An event is an object with $|\mathrm{occ}(A)|\ge1$ and $|\mathrm{vis}(A)|\ge4$.
With $\bar{\mathbf{e}}(S)$ the mean encoder feature over $S$, the fill
$\mathbf{f}(S)=\mathrm{mean}_{i\in S}\,\mathrm{pred}(\mathcal{T}\setminus S)_i$ is the prediction at $S$ when $S$ is
removed from the full token set $\mathcal{T}$, and
\[
\mathrm{POperm} \;=\; \cos\!\big(\mathbf{f}(\mathrm{occ}(A)),\, \mathbf{t}_A\big) \;-\; \cos\!\big(\mathbf{f}(\mathrm{occ}(A)),\, \bar{\mathbf{e}}(\mathrm{occ}(A))\big),
\]
The first term compares the fill with the template $\mathbf{t}_A=\bar{\mathbf{e}}(\mathrm{vis}(A))$, which is $A$ as the
encoder sees it while visible, and the second compares it with $\bar{\mathbf{e}}(\mathrm{occ}(A))$, which is the occluder
as the encoder sees it at those positions. POperm${}>0$ therefore means that the hidden object wins the fill. The
sanity control masks a random half of the \emph{visible} positions $\mathrm{vis}(A)$ instead and takes $\mathbf{t}_A$ from
the other half. There the fill does look like $A$ (\num{0.80} against \num{0.75} at occluded positions for V-JEPA2-L,
an ordering that holds for every trained model, see Appendix~\ref{app:audit} and the example event in
Figure~\ref{fig:event}).

\paragraph{What the readout can falsify.} V-JEPA2's predictor is trained to predict the encoder features of
what is visible, so at an occluded position the occluder is the training-optimal fill and a non-positive
POperm is the default for such a model. We therefore separate three claims about $A$, namely that
information about it exists somewhere in the model, that its identity can be read out of the prediction at
its position, and that it dominates that prediction. We do not deny the first and find evidence for it
(\S\ref{sec:fix}). A trained probe tests the second and POperm tests the third, so ``no permanence'' in this
paper means that the second and third fail.

\paragraph{Endpoints and controls.} Three endpoints calibrate $L$: a synthetic oracle with known leakage ($L{=}0$), the same architecture untrained ($L{=}1.00$), and token-level label shuffling ($L{=}1.16$). Shuffle endpoints land slightly above 1 because $L$ averages ratios, each with expectation
$1/(1-\nu^2)$ under a gamma denominator of coefficient of variation $\nu$ (Appendix~\ref{app:metric}); the bias
inflates endpoints only, so the separation we claim is conservative. The untrained and shuffle
endpoints come from the identical pipeline; the $L{=}0$ endpoint is analytic, since the in-model oracle, other
objects painted to background, gave $L=\num{0.334}$ on 12 clips, above the trained $\num{0.214}$ (Appendix~\ref{app:honesty}, row 3).

\paragraph{Statistics and data.} Statistics are clip-clustered throughout ($10^4$ permutations; bootstrap CIs resampling clips; Appendix~\ref{app:stats}). Data: MOVi-MC-AC \citep{moore2025xray,greff2022kubric} with amodal masks, DAVIS-2017 \citep{pont2017davis} and
YouTube-VOS \citep{xu2018youtube}, contributing 165 MOVi, 48 DAVIS and 49 YouTube-VOS clips for $L$ (Table~\ref{tab:modularity}) and
123 clips / 640 occlusion events at scale. All models are frozen, except the predictor
fine-tuned in \S\ref{sec:fix}.

\section{Video foundation models bind objects}
\label{sec:modularity}

\paragraph{Strong, and learned.} Deleting an object's history from the context damages that object's future prediction several times more than other objects' on average: $L=\num{0.229}$ on the pilot set and $\num{0.267}$ on 110 fresh clips, both far below their own
endpoints\ec{R} (Table~\ref{tab:bindmaint}; CIs in Table~\ref{tab:modularity}). The untrained network of the same architecture gives $\num{1.00}$ and token-level shuffling gives $\num{1.16}$, with CIs disjoint from the trained value: the binding is learned. It holds under the difference-form readout, across $\tau$, and on the large-object subset (Appendix~\ref{app:audit}). The V-JEPA2 scale axis (L/H/g, Table~\ref{tab:bindmaint}) confounds capacity with other training differences and supports no conclusion.

\paragraph{Not locality, not appearance.} A purely local predictor would produce low $L$ without any object binding, since same-object tokens are
nearby, and locality here is strong (Spearman $-\num{0.578}$ between a token's spatial distance to $A$ and its degradation). It does not
explain the effect: with distance partialled out over 91{,}219 token rows from 55 clips, same-object tokens
still degrade more (partial $\rho=+\num{0.299}$, CI [+.249,+.353]), and controlling appearance similarity as
well, the stronger carrier of the two, leaves $+\num{0.161}$, CI [+.127,+.197]\ec{S}. About 70\% of the raw
same-object effect (Spearman \num{0.54}) is locality plus appearance; the residual binding survives both. Both partials are
token-row-level with clip-clustered intervals; with the event-level partials of \S\ref{sec:fix} they are where our
aggregation rule is not applied to the estimand itself (Appendix~\ref{app:stats}).

\paragraph{Real video, and a second paradigm.} The effect generalizes to real video and to a diffusion video model, every setting far below its own
shuffle endpoint (Table~\ref{tab:modularity})\ec{S}. DAVIS is the weak setting, and it is weak for size and motion
rather than for realism, separating from YouTube-VOS at $d=0.88$ against $d=0.41$ for synthetic-to-YouTube-VOS
and replicating at $\num{0.624}$ on a disjoint split\ec{E}. Absolute $L$ is not comparable
across paradigms, whose ablation, tokenization and timesteps differ; the claim is within-setting separation
from the shuffle endpoint.

\section{Binding does not become object permanence}
\label{sec:permanence}

\subsection{No positive maintenance in any foundation model}

\begin{figure}[t]
  \centering
  \includegraphics[width=\linewidth]{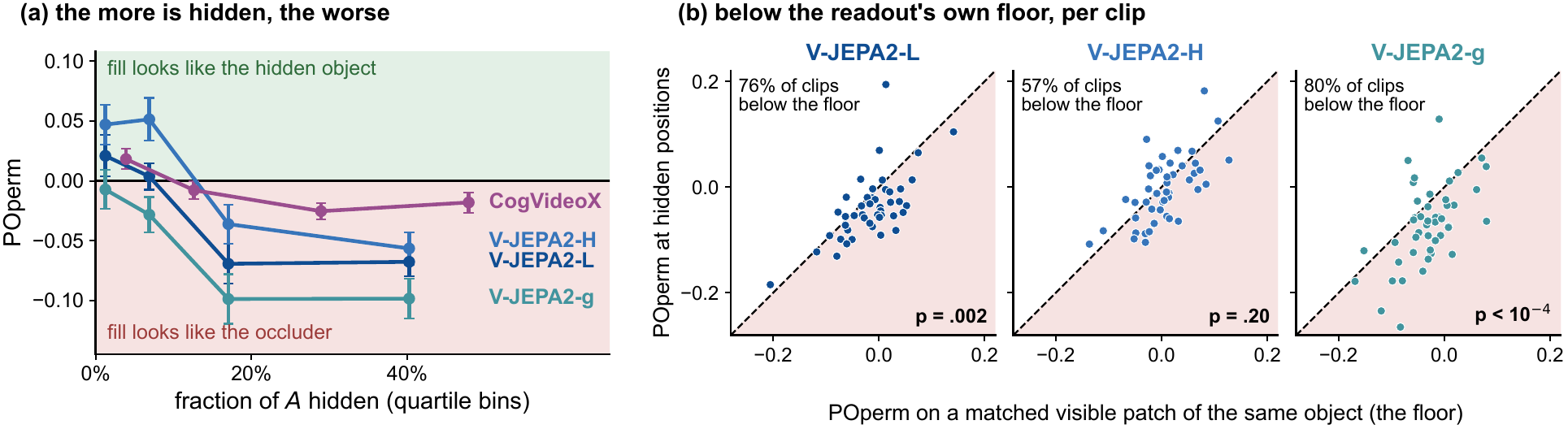}
  \caption{\textbf{The deficit grows with occlusion and, at two of three scales, sits below the readout's own floor.} \textbf{(a)} POperm against the fraction of $A$ hidden, $\mathrm{sev}(A)$, in quartile bins of equal $n$ with standard errors, for four video foundation models; bins are per object, and the clip-level statistics are in \S\ref{sec:permanence}. \textbf{(b)} Per clip (46 clips, 158 events), POperm at $A$'s hidden positions against the same contrast on a difficulty-matched visible patch of $A$, the readout's floor. Points below the diagonal are worse than the floor; $p$ tests the within-event difference.}
  \label{fig:permanence}
\end{figure}

At occluded positions the picture inverts (Table~\ref{tab:bindmaint}, Figure~\ref{fig:permanence}). No
tested foundation model maintains the hidden object: on the pilot scenes three of five sit significantly below zero and the other
two are indistinguishable from it\ec{S}, a pattern that holds for V-JEPA2-L at scale ($-\num{0.0199}$, $p{=}\num{0.0005}$,
640 events / 123 clips)\ec{R}. The one positive value is V-JEPA2-H's at scale, on one primary event per
clip: $+\num{0.033}$ ($p{=}.007$, 109 clips), but $+\num{0.033}$ ($p{=}.007$) in the matched world where the
object never existed, so it owes nothing to the object's history\ec{S}. The two
null rows are bounded: their CIs end at
$+\num{0.024}$ and $+\num{0.005}$, against $+\num{0.233}$ for the object-centric control. Only VideoMAE encodes the occluder by a wide margin (similarity \num{0.63} to $A$, \num{0.80} to the occluder).

Three controls close the obvious escapes. First, a \emph{trained} linear probe, the representation's best
chance to reveal the hidden object, names visible objects in held-out clips (top-1 $\num{0.88}$--$\num{0.91}$ in
V-JEPA2, $\num{0.69}$ in CogVideoX; chance $\num{0.21}$) yet at hidden positions returns the occluder more often than the hidden object in all four models, by a hair in V-JEPA2-L (\num{0.43} against \num{0.42}), and training makes
it score \emph{more} negative rather than less (Table~\ref{tab:permanence}), significantly so in two
of the four models ($p{=}.036$, $.013$), from one probe seed. Read at every layer of the predictor instead of its output, the occluder still wins at all three scales (Table~\ref{tab:layers}). The reading is not an artifact of the fill readout. Second, an
untrained network scores $\approx 0$ while its probe still works, so the deficit is learned
behaviour. Third, permanence degrades with occlusion severity $\mathrm{sev}(A)=|\mathrm{occ}(A)|/(|\mathrm{occ}(A)|+|\mathrm{vis}(A)|)$ in all four models: clip-wise mean
Spearman runs $-\num{0.25}$ to $-\num{0.39}$, negative in 71--83\% of clips\ec{S}, with POperm near zero
under light occlusion and $-\num{0.098}$ in the heaviest quartile (Figure~\ref{fig:permanence}a).

\paragraph{The readout's own zero point.} The same contrast on a \emph{visible} patch of the same object,
where the answer is unambiguously $A$, measures the readout's own bias (Figure~\ref{fig:permanence}b).
With $\partial_A\subseteq\mathrm{vis}(A)$ the visible tokens with a 4-neighbour attributed to another object, so the local
context is as heterogeneous as under an occluder, and $\mathbf{t}'_A=\bar{\mathbf{e}}(\mathrm{vis}(A)\setminus \partial_A)$, that contrast is
$\mathrm{POperm}^{\mathrm{vis}}=\cos(\mathbf{f}(\partial_A),\mathbf{t}'_A)-\cos(\mathbf{f}(\partial_A),\bar{\mathbf{e}}(\partial_A))$, and its mean, the floor, is $-\num{0.0149}$ for V-JEPA2-L and $-\num{0.0306}$ for
V-JEPA2-g ($p{=}.0005$), against $-\num{0.0005}$ and $-\num{0.0043}$ when the visible target is drawn at
random: the bias grows with local heterogeneity.
The corrected score $\mathrm{POperm}-\mathrm{POperm}^{\mathrm{vis}}$, both with template $\mathbf{t}'_A$, within
event, leaves V-JEPA2-L and -g negative at $p\le.002$ and V-JEPA2-H null ($p{=}.20$),
as it was before the correction (Table~\ref{tab:bindmaint})\ec{S}. About 40\% of the
raw deficit in the two significant models ($-0.038$, $-0.071$ under the matched template) is the estimator; the rest is not.

\subsection{An object-centric model maintains what the foundation models drop}

VideoSAUR \citep{zadaianchuk2023object} admits an analogous contrast. With $\mathbf{s}_o^{(t)}$ the slot
bound to object $o$ at occluded frame $t$, $\bar{\mathbf{s}}_A$ that slot averaged over the earlier frames where
$A$ is visible, and $\bar{\mathbf{s}}_{\mathrm{occ}}$ the occluder's slot averaged over the frames where it is visible,
$\mathrm{POperm}_{\mathrm{slot}}=\cos\big(\mathbf{s}_A^{(t)},\bar{\mathbf{s}}_A\big)-\cos\big(\mathbf{s}_A^{(t)},\bar{\mathbf{s}}_{\mathrm{occ}}\big)$.
It scores a \emph{state} against the object's own earlier state, POperm a prediction against the encoder
feature; both ask ``object or occluder'', in different spaces. It
gives $+\num{0.264}$, CI [$+.233$,$+.298$], on 117 events / 62 clips, 97\% of them positive\ec{R}.
It excludes 82\% of the scored events, those already occluded at frame 0, where $\bar{\mathbf{s}}_A$ falls back to $\mathbf{s}_A^{(t)}$
and the first term is 1 by construction; including them gives $+\num{0.358}$ (Appendix~\ref{app:honesty}). Three checks rule out slot bookkeeping. The maintained content (self term \num{0.912}) clears both the cross-slot floor (\num{0.581}) and
the occluder slot (\num{0.641}), and a checkpoint trained on a different distribution reproduces the result
($+\num{0.280}$). Its own endpoint follows the label-shuffle
construction of $L$, replacing the object's pre-occlusion identity with another object's, and gives $-\num{0.040}\pm\num{0.001}$
across three slot-initialisation seeds, so the margin above it in the seeded reruns ($+\num{0.267}$) is $+\num{0.307}\pm\num{0.008}$,
clip-$p{\le}10^{-4}$ in every seed\ec{R}. Most audited events sit at frame 1 or 2, where
$\bar{\mathbf{s}}_A$ pools one or two frames, yet the contrast holds at $+0.243$ for $t\ge5$ (18 events), $+0.23$ to
$+0.24$ above the endpoint across seeds (Appendix~\ref{app:metric})\ec{E}. A randomly initialised VideoSAUR is no endpoint: its slots
never bind (match coverage \num{0.512}$\to$\num{0.119}; Appendix~\ref{app:inventory}). And VideoSAUR's own \emph{mask} readout is negative
($-\num{0.261}$ on the same events): the model that maintains the object in its representation does not
reconstruct it in pixels. The floor and the second checkpoint rest on 30 and 29 audited
events from separate pilot runs (Appendix~\ref{app:inventory}).

The arms also pair on clips: all 62 audited VideoSAUR clips
are among the 109 fresh clips of the at-scale V-JEPA2 run, and within them the gap is
$+\num{0.292}$, CI [$+.252$,$+.332$], $p{\le}10^{-4}$, with VideoSAUR higher on 95\% of clips; V-JEPA2-L
sits at $-\num{0.027}$ [$-.044$,$-.012$] on the same scenes\ec{R}. The corpus is therefore not
what separates them; the readout space still could (Limitations). Each model is read in every variable that
could carry $A$: VideoSAUR's persistent slot, and for the foundation models the prediction, the encoder at
and around the hidden positions, a trained probe on the prediction and every layer of the predictor
(Table~\ref{tab:layers}). The gap says that only the slot yields
the hidden object, not that the two are scored on one scale.

\subsection{Mechanism: position-level evidence occupancy}

An occupant-swap counterfactual repaints the occluder and leaves the hidden object's history byte-identical. The fill changes with the
occupant alone ($1-\cos$ of $\num{0.038}$ between the two fills), its similarity to the original occluder
drops ($-0.014$, $p{=}.028$), and the hidden object is not restored, similarity to $A$ moving $-0.015$ ($p{<}10^{-4}$, 92 clips)\ec{S}. Identity at an occluded position is recomputed from
whatever currently occupies it, with no per-object state that this readout can detect.

\begin{table}[t]
\caption{\textbf{Binding without maintenance.} Every foundation model with an $L$ readout binds objects far
below the measured endpoints (V-JEPA2-L: $1.00$ untrained, $1.16$ shuffled; CogVideoX: $1.12$ shuffled), yet none keeps
a hidden object significantly above zero on these scenes (the one positive value at scale is history-independent,
\S\ref{sec:permanence}); the object-centric model does.
In parentheses: the within-event corrected score of \S\ref{sec:permanence}, measured for V-JEPA2 with the matched
template, under which the raw values are $-0.038$, $-0.005$, $-0.071$ (VideoSAUR, in slot space: its margin over
the shuffled endpoint in the seeded reruns). Full results in Tables~\ref{tab:modularity} and~\ref{tab:permanence}.}
\label{tab:bindmaint}
\vspace{2pt}
\centering
\small
\setlength{\tabcolsep}{6pt}
\begin{tabular}{llcc}
\toprule
\textbf{Model} & \textbf{Training} & \textbf{Binding} $L\downarrow$ & \textbf{Maintenance} POperm$\uparrow$ \\
\midrule
V-JEPA2-L & predictive & \textbf{0.229} & $-0.024$\;($-0.023$) \\
V-JEPA2-H & predictive & 0.404 & $+0.007$\;($-0.009$) \\
V-JEPA2-g & predictive & 0.431 & $-0.059$\;($-0.040$) \\
CogVideoX & diffusion & 0.395 & $-0.003$ \\
VideoMAE & masked AE & \emph{not measured} & $-0.177$ \\
\midrule
VideoSAUR & object-centric & \emph{built in (slots)} & $\mathbf{+0.264}$\;($\mathbf{+0.307}$) \\
\bottomrule
\end{tabular}
\end{table}

\section{The obvious fix is a prior amplifier}
\label{sec:fix}

\subsection{What occlusion-completion fine-tuning buys}

We fine-tuned only the 22M-parameter predictor, encoder frozen, on clips disjoint from every evaluation set.
With $\mathbf{f}_e=\mathbf{f}(\mathrm{occ}(A_e))$ the fill of event $e$ and $\mathcal{E}_j$ the events of training
clip $j$, one step per clip minimizes
$\ell_j=|\mathcal{E}_j|^{-1}\sum_{e\in\mathcal{E}_j}\big[1-\cos\big(\mathbf{f}_e,\bar{\mathbf{e}}(\mathrm{vis}(A_e))\big)\big]$
with the template fixed. This objective is one minus the \emph{first term} of POperm on the same tokens, so a positive
held-out POperm shows the objective generalizes across scenes; whether the model tracks is tested by the
erased-history counterfactual below. The fine-tuning flips
the metric and pays off on a task (Table~\ref{tab:fix}). Two epochs turn held-out
permanence positive and eight buy the task result, identification of the occluded object as
$\hat{o}_e=\arg\max_{g}\cos(\mathbf{f}_e,\mathbf{t}_g)$ over the scene's objects with at least four attributed tokens,
$\mathbf{t}_g=\bar{\mathbf{e}}(\{i:\mathrm{obj}(i)=g\})$\ec{R}. The gain transfers to a regime the
fine-tuning never saw, strictly causal past-only prediction, and to real video in 6/6 domain$\times$seed
combinations (Figure~\ref{fig:transfer}a)\ec{R}; the causal regime, not the identification number, is the
independent evidence here.

The two-epoch point is also nearly free ($\Delta L=\num{0.000}\pm0.012$ across three seeds) while the
eight-epoch schedule costs $\Delta L=+\num{0.039}$ (clip-$p{=}.35$, not significant but no longer
null-centred), with a single-seed sweep putting the knee at 1--2 epochs (Figure~\ref{fig:tradeoff})\ec{S}.
Both are read on 16 held-out clips (baseline $L$ CI [.151,.299]), so the design resolves a binding cost only
down to about $\pm0.04$. All seeds share the 40 training clips, and two epochs was read off that sweep on 14
evaluation clips, which the 123 at-scale clips include beside 109 fresh ones.

\subsection{The fill gain reproduces in worlds where the object never existed}

\begin{figure}[t]
  \centering
  \includegraphics[width=\linewidth]{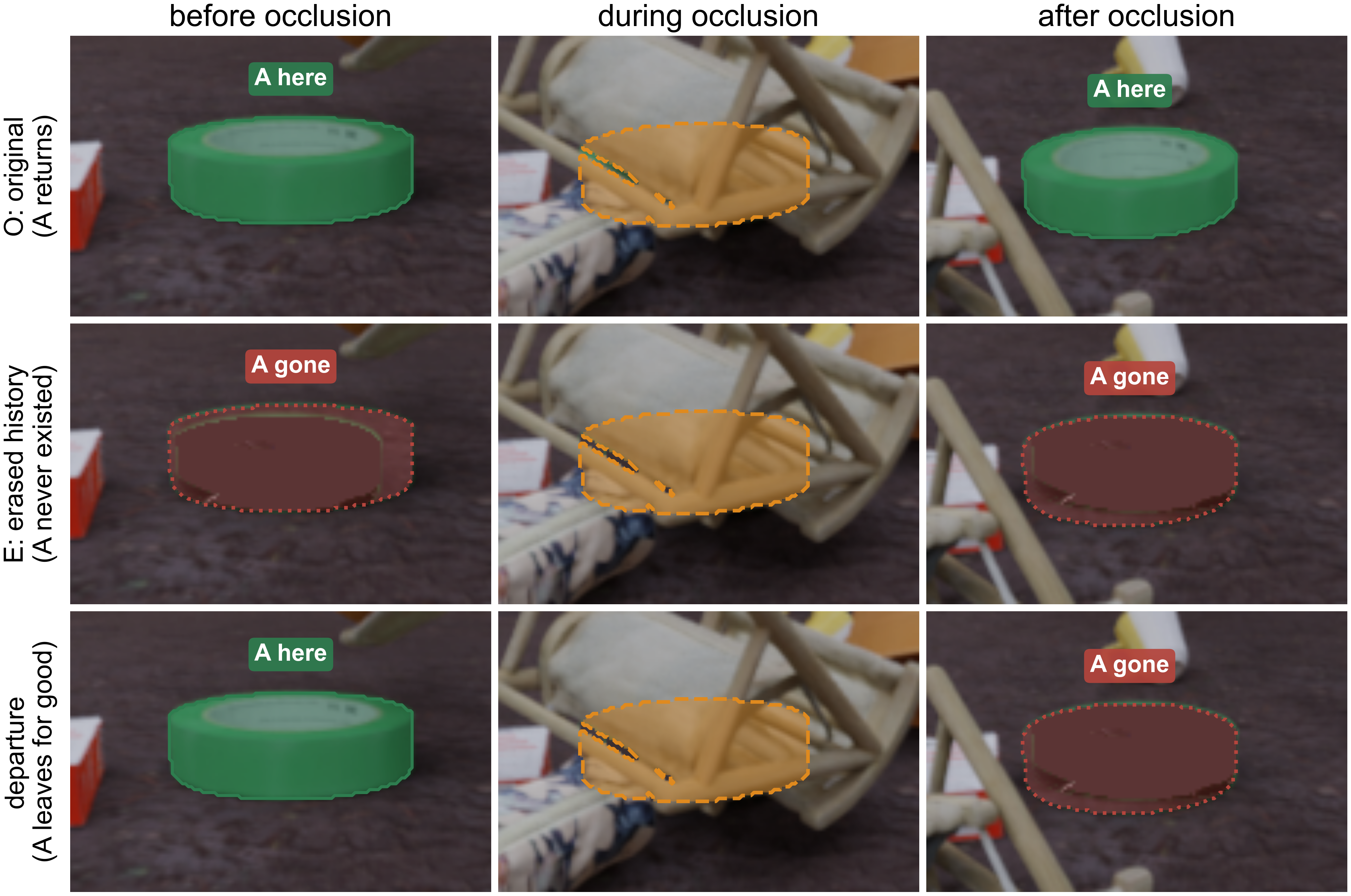}
  \caption{The paired counterfactual worlds, built from one clip. \textbf{O}: the original. \textbf{E}: $A$ is
painted out wherever it is visible, so it never existed. \textbf{Departure}: $A$ is visible before the
occlusion and never returns. The hidden region is pixel-identical in all three during the occlusion, so any
difference in the fill there can only come from $A$'s history. Green: $A$ visible; orange dashed: its amodal
position while hidden; red dotted: where $A$ has been erased.}
  \label{fig:worlds}
\end{figure}

The natural reading, that the model learned to track objects through occlusion, is wrong. Build an \emph{erased-history} version of each clip in which $A$ is
painted out wherever it is visible, leaving the occluded region pixel-identical
(Figure~\ref{fig:worlds}): the only difference between the two worlds is whether $A$ has a history. Writing
$r(w,m)$ for a readout in world $w \in \{\mathrm{O}, \mathrm{E}\}$ under model $m \in \{\text{base},\text{fixed}\}$, the fix's
gain in each world and the history sensitivity it adds are
\begin{equation*}
\Delta_w \;=\; r(w,\text{fixed}) - r(w,\text{base}),
\qquad
\mathrm{dd} \;=\; \Delta_{\mathrm{O}} - \Delta_{\mathrm{E}} .
\end{equation*}
The two accounts predict opposite things: tracking needs the object to have existed
($\Delta_{\mathrm{E}} \approx 0$, $\mathrm{dd}\approx\Delta_{\mathrm{O}}$), a history-blind prior does not
($\Delta_{\mathrm{E}} \approx \Delta_{\mathrm{O}}$, $\mathrm{dd}\approx 0$).

 The second account wins (Table~\ref{tab:worldgain}; Figure~\ref{fig:amplifier}): $\Delta_{\mathrm{E}}$ is \num{90}--\num{97}\% of $\Delta_{\mathrm{O}}$ at
every scale. $\mathrm{dd}$ is indistinguishable from zero for L ($+\num{0.003}$, 90\% CI
[$-.001$,$+.007$]) and small but detectable for H and g ($+\num{0.010}$ and $+\num{0.012}$, $p{\le}.001$), about a tenth of their gain\ec{R}. What the fix
injects is generic object content: against a position-matched reference the shift toward $A$ is
$+\num{0.062}$ and toward an \emph{uninvolved} object $+\num{0.047}$, not a significant difference.

\begin{table}[t]
\caption{\textbf{The fix barely needs the object's history.} Fill similarity to $A$ before and after
occlusion-completion fine-tuning, in the original world (O) and the world where $A$ never existed (E);
109 paired events per scale (14 clips scored against a wrong erased video in our first run are excluded,
honesty row 28). The gain in E is 90--97\% of the gain in O.}
\label{tab:worldgain}
\centering
\small
\setlength{\tabcolsep}{5pt}
\begin{tabular}{lcccccc}
\toprule
 & \multicolumn{2}{c}{\textbf{V-JEPA2-L}} & \multicolumn{2}{c}{\textbf{V-JEPA2-H}} & \multicolumn{2}{c}{\textbf{V-JEPA2-g}} \\
\cmidrule(lr){2-3}\cmidrule(lr){4-5}\cmidrule(lr){6-7}
\textbf{Fill similarity to $A$} & O & E & O & E & O & E \\
\midrule
baseline & 0.774 & 0.755 & 0.750 & 0.746 & 0.756 & 0.746 \\
fine-tuned & 0.879 & 0.857 & 0.860 & 0.846 & 0.876 & 0.854 \\
\midrule
\emph{gain} & $+0.105$ & $+0.102$ & $+0.110$ & $+0.100$ & $+0.120$ & $+0.108$ \\
\emph{gain in E / gain in O} & \multicolumn{2}{c}{0.97} & \multicolumn{2}{c}{0.91} & \multicolumn{2}{c}{0.90} \\
\bottomrule
\end{tabular}
\end{table}

The baseline arm of the same counterfactual corrects our negative result in the other direction: four
readouts (the fill and three encoder-side ones, Appendix~\ref{app:metric}) show an original-minus-erased difference of $+\num{0.012}$ to $+\num{0.036}$ for V-JEPA2-L ($p{<}10^{-4}$;
$d{=}0.65$ on the fill readout, 109 paired events); the fill difference is $+\num{0.010}$ for g and not significant for H
($+\num{0.004}$, $p{=}.12$). The hidden object does leave a trace, subdominant and
losing the contrast readout that pits $A$ against the occluder, and it is specific to the erased object
rather than a side effect of repainting (difference-of-differences against an uninvolved object $+\num{0.011}$
and $+\num{0.030}$, $p{<}10^{-4}$)\ec{S}. Against an untrained network (both rerun on all 123 clips with the corrected
code) the traces split: the encoder trace at the hidden location is \emph{larger} untrained ($+\num{0.029}$
against $+\num{0.013}$) and is attention-level pixel leakage, the pooled scene trace does not differ from the
untrained one, and the best-matching scene token keeps a learned excess ($+\num{0.036}$ against $+\num{0.010}$,
$p{<}10^{-4}$)\ec{R}; whether the predictor-side trace is learned stays open, since an untrained predictor's
fill has cosine \num{-0.01} to every reference and so cannot show a difference.

\paragraph{What the fix is, precisely.} Three results keep the fix from being metric gaming. It adds no false reports. In erased-history worlds, false reports of $A$ do not rise from the baseline's \num{.31} ($-\num{0.009}$, $p{=}.72$, 122 clips; the
event-level rate moves $+\num{0.005}$; Appendix~\ref{app:stats}). The task gain is conditional on the object having existed: the original-minus-erased gap in reporting $A$ grows \num{.058}$\to$\num{.156}, a factor of \num{2.7}. In a departure world the fine-tuned model reports $A$ \emph{less} often than the baseline (\num{.451}$\to$\num{.361}), so its gap to the original world grows \num{.041}$\to$\num{.131}, a factor of \num{3.2}. A violation-of-expectation readout (Appendix~\ref{app:metric}) also moves, from $-\num{0.021}$ to $+\num{0.012}$ ($p{=}.0005$)\ec{S}, but calibrated against a never-occluded object painted out at the same moment the change is not specific to the hidden object ($+\num{0.007}$, $p{=}.32$, 33 clips; Table~\ref{tab:voe})\ec{E}.

The account that fits all of this is narrow and mechanical: fine-tuning installs a largely history-blind
de-occlusion prior, ``put object-like content behind occluders'', which suppresses occluder dominance and lets
the baseline's weak echo win the argmax, so the task gain depends on history while the fill gain barely does.
Its one direct prediction, that events with a larger baseline echo
flip to $A$ more often, holds in direction only (Spearman $+0.18$ over the 61 events the baseline got wrong,
$p{=}.176$)\ec{E}. The gain is real; at the feature level it adds little history sensitivity (none detectable for L, about a
tenth of the gain for H and g), and nothing here shows that it adds tracking.
Training on the counterfactual itself adds little more at our budget (two epochs, 38 clips). With $A$ as
the target in the original and the occluder in the erased world, only $A$'s history can separate the two
targets, yet the fill difference exceeds the single-world fix's by only $+0.002$ (L, three seeds), $+0.003$ (H) and $+0.002$ (g), under 3\%
of the gain, while the fill shifts toward the occluder in both worlds (Table~\ref{tab:paired}).

\subsection{The failure regime: long occlusions, at any depth}

The fix has a boundary, and it is temporal. Severity mixes two per-event axes. With $h_t$ and $v_t$ the numbers of
tokens of $\mathrm{occ}(A)$ and $\mathrm{vis}(A)$ in time bin $t$ and $\mathcal{B}_h=\{t:h_t>0\}$ among the bins $\mathcal{B}$
where $A$ is present, $\mathrm{depth}=|\mathcal{B}_h|^{-1}\sum_{t\in\mathcal{B}_h}h_t/(h_t+v_t)$ is how much of $A$ is hidden
while hidden and $\mathrm{duration}=|\mathcal{B}_h|/|\mathcal{B}|$ for how much of its presence: fractions, not pixel areas
or frame counts, correlating weakly (Spearman $0.23$). Within an event the baseline deficit is full-size at onset and does
not deepen (Appendix~\ref{app:metric}), so duration effects below are differences between events,
not decay within one. The partial Spearman correlations below control the other axis (event-level,
cluster-bootstrap CIs, 640 events / 123 clips; Table~\ref{tab:depthdur} has the rest). The baseline
deficit grows with both (depth
$-\num{0.20}$ [$-.28$,$-.13$], duration $-\num{0.13}$ [$-.21$,$-.04$])\ec{E}. The gain depends on duration
alone ($-\num{0.324}$ [$-.393$,$-.251$]; $-\num{0.345}$ on 56 events / 14 clips), not on depth ($+\num{0.045}$, CI
containing zero at both sizes)\ec{R} (Figure~\ref{fig:durdepth}). After the fix the depth term is where it
was ($-\num{0.22}$ [$-.30$,$-.14$])\ec{E} and the duration term has grown to $-\num{0.577}$
[$-.638$,$-.512$]: the fix lifts every depth by about the same amount, and long occlusions least. On 56 events / 14 clips the
gain falls $+\num{0.115}/{+}\num{0.103}/{+}\num{0.033}$ by duration tertile, against the expectation we had
recorded, and the ordering survives a severity-independent template control\ec{S}.

Training-signal allocation does not explain the long-occlusion deficit: reweighting the loss 10$\times$ toward long occlusions
leaves the long-occlusion gain unmoved across three seeds\ec{R}. A largely history-blind prior predicts exactly this: it is anchored on what was visible a
moment ago, so there is no track to extend, and duration is the axis on which a prior cannot substitute for
state. The boundary belongs to the permanence readout: on identification the gain runs the other way by
duration tertile ($+\num{0.03}/{+}\num{0.14}/{+}\num{0.15}$) while the fill's margin shift is flat
($+\num{0.017}/{+}\num{0.017}/{+}\num{0.019}$), so which argmax flips depends on where the baseline margin
sat\ec{E}.

\section{Discussion}
\label{sec:discussion}

Object structure inside the video foundation models we test is real, causal and learned, and it does not amount to maintaining a
hidden object in the prediction: on the same 62 clips V-JEPA2-L's contrast is negative ($-0.027$) and an object-centric
model's is $+0.26$. The corpus is ruled out as the cause; the readout space remains open (Limitations).

\paragraph{Why binding without maintenance.} The training objective offers an explanation, which we state as
such rather than as a tested mechanism. Masked feature prediction rewards using an object's own past tokens to
predict its future tokens, because objects move coherently, and this is the binding that $L$ measures. At an
occluded position, however, it rewards predicting the occluder, so nothing in the loss pays for carrying $A$
through the occlusion. The layer readouts fit this account best. $A$ dominates at no layer, and what depends
on $A$'s existence at its position is small at every depth (Table~\ref{tab:layers}), part of it possibly $A$'s
pixels leaking into nearby tokens (Appendix~\ref{app:honesty}, row 15), so it bounds from above the history
that reaches $A$'s position. Paired fine-tuning (\S\ref{sec:fix}) does pay for carrying $A$, but it starts from
this weak signal. Until the predictor can separate the two worlds, a fill between $A$ and the occluder in both
is the cheapest way to lower the paired loss, and two epochs produce mainly that, since the erased-world target
pulls the fill away from $A$ almost equally in the two worlds ($-0.033$ and $-0.035$ for L,
Table~\ref{tab:paired}). The limitation is not one of access, because a feedforward predictor, whose only state
is attention to past tokens, has $A$'s past tokens in its context. Whether a longer schedule would turn the weak
signal into history-dependent filling, or whether such a predictor needs persistent state for it, our data do
not decide, and VideoSAUR cannot separate the two, because it differs from V-JEPA2 in objective as well as
architecture.

The
practical deliverable is a control: occlusion-completion fine-tuning improves every permanence number we
have while making the prediction depend on the object's history only marginally, which the erased-history counterfactual shows by reusing the evaluation
clips with one object painted out; any claim of learned object permanence should pass it. The next measurements are a longer paired schedule
and the same contrast on a video model that carries state.

\paragraph{Limitations.} Every foundation model tested is a feedforward predictor, carrying no state across time
beyond its input window and none per object, and the positive control is one object-centric architecture, so that side of the dissociation is
$n{=}1$ in architectures and rests on 117 audited events. Real video is two datasets with pasted occluders, leaving natural occlusion
statistics untested, and absolute values are readout-dependent, so differences and not levels carry the
claims: ``no permanence'' means that the hidden object neither dominates nor can be read out of the prediction at
its position while a subdominant trace remains, not amnesia. POperm's own bias is measured (\S\ref{sec:permanence}); the correction is a difference of two contrasts on
the same event, so it inherits both their variances, and it is single-pass at each scale. POperm compares
cosines of mean features, and the number of tokens averaged rises with severity, so part of Figure~\ref{fig:permanence}a's
gradient may belong to the estimator; per-token cosines would separate the two and were not computed. The two arms of the dissociation are matched on clips and on
endpoint construction but still read different spaces, and no readout we have scores a slot model and a
feedforward predictor identically.

\subsection*{AI use statement}
Generative AI tools were used for the following tasks on the policy's required-disclosure
list: proposing and refining hypotheses; designing and giving feedback on methodology and
experiments, including several of the controls reported here; implementing methods, that is
the analysis and plotting code; cleaning and reformatting data, in the form of re-analyses of
stored per-event records; developing the conceptual framing of the results; and interpreting
results. On the same list, we did not use generative AI to generate synthetic data sets: the
video corpora are public releases, and the counterfactual worlds were produced by
deterministic scripts. Formulating or proving mathematical claims, assisting with
translation, and qualitative or thematic data analysis do not apply to this work. Beyond
that list, generative AI was also used to search for related work, to draft sections of the paper
and to polish its writing.

We reviewed the AI-assisted work as follows. Every number in the paper is traced to a stored
artifact (Appendix~\ref{app:inventory}) and was re-checked against that artifact by script,
which is how four transcription errors were caught; reading the implementations caught a contaminated
positive control (Appendix~\ref{app:honesty}, row 16).
Controls proposed with AI assistance were run and their outcomes recorded whether or not they
favoured our claims; the corrections that followed are listed in Appendix~\ref{app:honesty}.
Every citation added with AI assistance was checked against the publisher or arXiv record
before inclusion. The authors set the research direction, decided which experiments to run
and when to stop, and made every positioning, retraction and scoping decision. We take
responsibility for the final content of this work, including text, claims and artifacts
produced with the aid of generative AI.

\subsection*{Ethics statement}
This work measures publicly released models on public video corpora. It involves no human
subjects, collects no personal data, and releases no new imagery. The synthetic corpus is
MOVi-MC-AC \citep{moore2025xray}, rendered with Kubric \citep{greff2022kubric} and released under CC~BY~4.0; DAVIS-2017 \citep{pont2017davis} and
YouTube-VOS \citep{xu2018youtube} are used under their published terms, and the conference supplement contains
derived per-event measurements and scripts, without redistributing the video datasets. The
six models are public checkpoints used forward-only, with one exception: a 22M-parameter
predictor fine-tuned on occlusion completion, which changes how an existing model fills
occluded regions and confers no capability its base model did not have.

Two risks are specific to a negative result of this kind. It can be over-read as a claim about
video foundation models in general, so the scope is stated wherever the claim is made: every model we test
is a feedforward predictor without persistent per-object state, and the object-centric contrast
rests on one architecture. It can also be over-read as a claim that occlusion handling in
deployed systems is unsafe, which we do not test; nothing here is an evaluation of a deployed
tracker. Working the other way, the fix we report improves an occlusion benchmark while
adding no object tracking, and we say so explicitly rather than reporting the benchmark gain
alone. The record of what we retracted along the way (Appendix~\ref{app:honesty}), including a
positive control we found to be contaminated and corrected downward, is part of this paper.

\subsection*{Reproducibility statement}
The probe is defined in Section~\ref{sec:method}: token attribution and the context-removal
counterfactual, then the permanence readout with its sanity control, then the calibrated
endpoints, the matched controls and the statistics protocol.
Appendix~\ref{app:metric} gives the distance readouts and the derivation of the endpoint bias,
Appendix~\ref{app:audit} the attribution audit and the $\tau$ sweep, and Appendix~\ref{app:stats}
the statistical protocol: clip-clustered permutation tests, cluster bootstraps, the
de-pseudo-replication rule, the multiplicity treatment, and the rule for reporting multi-seed
families. Appendix~\ref{app:inventory} maps every claim in the paper to the script that produced
it and to the stored artifact that holds its numbers.

The supplementary material prepared for the \href{https://openreview.net/forum?id=2KvSYrWwH6}{conference submission} contains those artifacts, one JSON file per run, together
with every script that produced them, the plotting scripts that redraw each data figure from them,
the re-analysis scripts, among them the audit that recomputes the positive control on events with
pre-occlusion history, and the download and preprocessing scripts for the three corpora. Run from the
package on a CPU, every re-analysis reproduces its stored artifact exactly and every data figure is
pixel-identical to the one printed here. The three figures that show video frames need the corpus,
since no frames are shipped, and table entries are read from the artifacts Appendix~\ref{app:inventory} names. Models are public checkpoints
used forward-only, so the only training to reproduce is the 22M-parameter predictor fine-tune:
40 training clips, at most eight epochs, three seeds, with the seeds and the schedule reported
alongside each number that depends on them. Compute is modest by construction, since the probe
costs $K{+}1$ forward passes per clip and fits no parameters.

Two limits on what reproduction can establish. This work was not preregistered: ``replication''
here means re-running a fixed analysis on held-out scenes, results carried over from an earlier
pass are marked \ec{S}, and post-hoc analyses are marked \ec{E}. And the corrections we made are
part of the record rather than hidden by it, so a reader who reruns the positive control will
obtain the audited $+\num{0.264}$ of Table~\ref{tab:permanence} up to slot-initialisation seed
($+\num{0.267}\pm\num{0.009}$ over three seeds), not the $+\num{0.358}$ that the unaudited event set
gives. VideoSAUR draws its initial slots at random and the original run did not seed them
(Appendix~\ref{app:honesty}); the endpoint script takes an explicit \texttt{-{}-torch\_seed}.

\bibliography{references}
\bibliographystyle{iclr2027_conference}

\appendix

\section{Notation}
\label{app:notation}

{\footnotesize
\setlength{\tabcolsep}{4pt}
\begin{longtable}{>{\raggedright\arraybackslash}p{0.22\linewidth}>{\raggedright\arraybackslash}p{0.58\linewidth}>{\raggedright\arraybackslash}p{0.11\linewidth}}
\caption{Symbols, in order of first use. Bold lower case is a feature vector; roman names are estimators.}
\label{tab:notation}\\
\toprule
\textbf{Symbol} & \textbf{Meaning} & \textbf{Where} \\
\midrule
\endfirsthead
\toprule
\textbf{Symbol} & \textbf{Meaning} & \textbf{Where} \\
\midrule
\endhead
\multicolumn{3}{l}{\emph{Tokens and objects}} \\
$\mathcal{T}$, $i$, $t_i$ & the clip's tokens; a token; its time bin & \S\ref{sec:method} \\
$T$, $t^{*}$ & number of time bins; the split $\lfloor T/2\rfloor$ & \S\ref{sec:method} \\
$o$, $A$, $B$, $g$ & objects; $A$ the ablated or hidden one, $g$ a gallery candidate & \S\ref{sec:method}, \S\ref{sec:fix} \\
$c_o(i)$, $\tau$ & fraction of token $i$'s patch-tubelet covered by $o$; attribution threshold ($0.5$) & \S\ref{sec:method} \\
$\mathrm{obj}(i)$, $\emptyset$ & the object token $i$ is attributed to; unattributed & \S\ref{sec:method} \\
$\mathrm{early}(A)$, $\mathrm{late}(A)$ & $A$'s tokens with $t_i<t^{*}$ and with $t_i\ge t^{*}$ & \S\ref{sec:method} \\
$\mathrm{pred}(S)_i$ & the frozen predictor's output at token $i$ given context $S$ & \S\ref{sec:method} \\
$\mathbf{e}_i$, $\bar{\mathbf{e}}(S)$ & encoder feature of token $i$; its mean over the set $S$ & \S\ref{sec:method} \\
\midrule
\multicolumn{3}{l}{\emph{Binding}} \\
$\mathcal{C}$ & context: every token with $t_i<t^{*}$, background included & \S\ref{sec:method} \\
$K$ & number of objects present in both halves & \S\ref{sec:method} \\
$\mathrm{dist}$ & cosine distance $1-\cos$ (relative $L_2$ in Appendix~\ref{app:metric}) & \S\ref{sec:method} \\
$D[A,B]$ & degradation of $B$'s late predictions when $\mathrm{early}(A)$ leaves the context & \S\ref{sec:method} \\
$L$, $\mathrm{SI}$ & leakage ratio; its difference form & \S\ref{sec:method} \\
\midrule
\multicolumn{3}{l}{\emph{Permanence}} \\
$M_A$ & tokens whose patch-tubelet $A$'s amodal mask covers by more than $0.3$ & \S\ref{sec:method} \\
$\mathrm{vis}(A)$, $\mathrm{occ}(A)$ & tokens of $M_A$ where $A$, or another object, is seen & \S\ref{sec:method} \\
$\mathbf{f}(S)$ & fill: mean prediction over $S$ when $S$ is removed from $\mathcal{T}$ & \S\ref{sec:method} \\
$\mathbf{t}_A$ & template of $A$: $\bar{\mathbf{e}}(\mathrm{vis}(A))$, or of a random half & \S\ref{sec:method} \\
$\mathrm{POperm}$ & fill contrast, hidden object minus occluder & \S\ref{sec:method} \\
$\mathrm{sev}(A)$ & occlusion severity, the hidden share of $\mathrm{vis}(A)\cup\mathrm{occ}(A)$ & \S\ref{sec:permanence} \\
$\partial_A$, $\mathbf{t}'_A$ & visible tokens of $A$ bordering another object; template without them & \S\ref{sec:permanence} \\
$\mathrm{POperm}^{\mathrm{vis}}$ & the same contrast on $\partial_A$, the readout's floor & \S\ref{sec:permanence} \\
$\mathbf{s}_o^{(t)}$, $\bar{\mathbf{s}}_A$, $\bar{\mathbf{s}}_{\mathrm{occ}}$ & VideoSAUR slot of $o$ at frame $t$; pooled slot of $A$, of the occluder & \S\ref{sec:permanence} \\
$\mathrm{POperm}_{\mathrm{slot}}$ & the contrast in slot space & \S\ref{sec:permanence} \\
\midrule
\multicolumn{3}{l}{\emph{The fix}} \\
$e$, $A_e$, $\mathbf{f}_e$ & an occlusion event; its hidden object; its fill $\mathbf{f}(\mathrm{occ}(A_e))$ & \S\ref{sec:fix} \\
$\mathcal{E}_j$, $\ell_j$ & events of training clip $j$; its fine-tuning loss & \S\ref{sec:fix} \\
$\mathbf{t}_g$, $\hat{o}_e$ & gallery template; the object identified at event $e$ & \S\ref{sec:fix} \\
$w$, $m$, $r(w,m)$ & world (O original, E erased history); model (base, fixed); a readout & \S\ref{sec:fix} \\
$\Delta_w$, $\mathrm{dd}$ & gain of the fix in world $w$; history sensitivity $\Delta_{\mathrm{O}}-\Delta_{\mathrm{E}}$ & \S\ref{sec:fix} \\
$h_t$, $v_t$ & tokens of $\mathrm{occ}(A)$, of $\mathrm{vis}(A)$ in time bin $t$ & \S\ref{sec:fix} \\
$\mathcal{B}$, $\mathcal{B}_h$ & bins where $A$ is present; where it is hidden & \S\ref{sec:fix} \\
$\mathrm{depth}$, $\mathrm{duration}$ & hidden share while hidden; hidden share of the bins & \S\ref{sec:fix} \\
\midrule
\multicolumn{3}{l}{\emph{Appendix readouts and statistics}} \\
$W$, $\theta$, $d_e$, $p_W$ & probe map, temperature, encoder width, probe probability & App.~\ref{app:metric} \\
$R_A$, $P$, $\sigma_w$ & $A$'s re-emergence tokens; the context before them; surprise in world $w$ & App.~\ref{app:metric} \\
$X_A$, $Y_A$, $\mu$, $a$, $\nu$ & numerator, denominator of $L$'s ratio; their shuffle mean; gamma shape; coefficient of variation & App.~\ref{app:metric} \\
$j$, $J$, $x_j$, $\bar{x}$ & clip index; number of clips; within-clip mean; mean over clips & App.~\ref{app:stats} \\
$N$, $b$, $\varepsilon^{(b)}_j$ & permutation draws; draw index; random signs & App.~\ref{app:stats} \\
$p$, $d$, $\rho$ & $p$-value; Cohen's $d$; Spearman correlation & throughout \\
\textsf{R}, \textsf{S}, \textsf{E} & evidence classes, written as superscripts: replicated, single pass, post-hoc & \S\ref{sec:intro} \\
\bottomrule
\end{longtable}}

\section{Experiment inventory}
\label{app:inventory}
Every number in the paper is backed by a stored JSON artifact in the conference supplement; the table gives
claim $\to$ script $\to$ artifact. The rows below cover every claim in the main text, including the
checks added after the first submission draft (P3--P6, P8).

{\footnotesize
\setlength{\tabcolsep}{4pt}
\begin{longtable}{>{\raggedright\arraybackslash}p{0.27\linewidth}>{\raggedright\arraybackslash}p{0.16\linewidth}>{\raggedright\arraybackslash}p{0.47\linewidth}}
\caption{Claim, producing script and stored artifact for every result in the paper.}\\
\toprule
Claim (section) & Script & Artifact \\
\midrule
\endfirsthead
\toprule
Claim (section) & Script & Artifact \\
\midrule
\endhead
\midrule
$L$, synthetic and real, both readouts (\S\ref{sec:modularity}) & \texttt{phaseF5} & \texttt{phaseF5\_predmetric\_*} (3 scales $\times$ 2 readouts $\times$ 3 datasets) \\
Endpoint calibration, synthetic oracle & \texttt{phaseF1}, \texttt{phaseF6} & \texttt{phaseF5\_f1\_oracle\_*}, \texttt{phaseF6\_calibration\_*} \\
Attribution audit, $\tau$ sweep, big-object subset & \texttt{phaseF7} & \texttt{phaseF7\_audit}, \texttt{phaseF5\_*\_tau03/tau07/top2/top3} \\
$L$ replication on fresh scenes & \texttt{phaseF30} & \texttt{phaseF30\_L\_at\_scale} \\
Diffusion arm, timestep sweep & \texttt{phaseF8} & \texttt{phaseF8\_cogvideox\_t*} (3 timesteps, shuffle, DAVIS) \\
Distance-matched control & \texttt{phaseF37} & \texttt{phaseF37\_distance\_control} \\
Appearance-matched control & \texttt{phaseF41} & \texttt{phaseF41\_appearance\_control} \\
POperm, V-JEPA2 three scales, untrained & \texttt{phaseF11} & \texttt{phaseF11\_amodal\_perm*} (3 scales, untrained) \\
POperm, diffusion & \texttt{phaseF12} & \texttt{phaseF12\_cogvideox\_perm\_t100} \\
Trained linear probe & \texttt{phaseF13(b)} & \texttt{phaseF13\_perm\_probe\_*}, \texttt{phaseF13b\_cogvideox\_probe\_*} \\
POperm, masked autoencoder & \texttt{phaseF20} & \texttt{phaseF20\_videomae\_permanence\{,\_ext\}} \\
Positive control, cross-slot floor, second checkpoint & \texttt{videosaur} & \texttt{videosaur\_permanence*} (pilot, ext, movi-e, x-slot, untrained) \\
Domain reversal on real video & \texttt{videosaur}, \texttt{phaseF25} & \texttt{videosaur\_permanence\_davis/ytvos}, \texttt{phaseF25\_real\_permanence*} \\
Occlusion-completion fine-tuning & \texttt{phaseF15} & \texttt{phaseF15\_finetune\_permanence} \\
Downstream identification & \texttt{phaseF16}, \texttt{phaseF33} & \texttt{phaseF16\_downstream\_utility}, \texttt{phaseF33\_downstream\_at\_scale} \\
Binding cost, trade-off curve & \texttt{phaseF17}, \texttt{phaseF18} & \texttt{phaseF17\_modularity\_preserv.}, \texttt{phaseF18\_tradeoff\_curve} \\
Causal past-only regime & \texttt{phaseF21}, \texttt{phaseF32} & \texttt{phaseF21\_causal\_permanence}, \texttt{phaseF32\_causal\_at\_scale} \\
Multi-seed stability & \texttt{phaseF27}, \texttt{phaseF28} & \texttt{phaseF27\_multiseed}, \texttt{phaseF28\_downstream\_multiseed} \\
Mechanism at scale: depth, duration, gating & \texttt{phaseF29}, \texttt{phaseF23}, \texttt{F23b}, \texttt{F35} & \texttt{phaseF29\_expanded\_mech.}, \texttt{phaseF23\_duration\_vs\_degree}, \texttt{F23b\_interaction}, \texttt{F35\_cluster\_sens.} \\
Within-event decay, visibility control & \texttt{phaseF34} & \texttt{phaseF34\_decay\_curve} \\
Duration reweighting, 3 seeds & \texttt{phaseF24} & \texttt{phaseF24\_heavy\_weighted\_fix*} (3 seeds) \\
Depth/duration, baseline, gain and post-fix & \texttt{P8} (on F23, F29 rows) & \texttt{P8\_depth\_duration\_decomposition} \\
Erased-history counterfactual, 3 scales & \texttt{phaseF36} & \texttt{phaseF36\_object\_memory*}, \texttt{F36\_supplement\_dd*} (3 scales) \\
Template specificity, position control & \texttt{phaseF38} & \texttt{phaseF38\_template\_spec.}, \texttt{F38\_supplement\_location} \\
Hallucination rate, gain decomposition & \texttt{phaseF39}, \texttt{F42} & \texttt{phaseF39\_hallucination\_rate\_*}, \texttt{F42\_gain\_decomposition} \\
Departure world, violation of expectation & \texttt{phaseF40} & \texttt{phaseF40\_departure\_voe} \\
Occupant swap & \texttt{phaseF43} & \texttt{phaseF43\_occupant\_swap} \\
Frame-0 audit of the positive control (\S\ref{sec:permanence}) & \texttt{P3} & \texttt{P3\_videosaur\_frame0\_audit} \\
Clip-paired dissociation, hallucination test (\S\ref{sec:permanence}, \S\ref{sec:fix}) & \texttt{P4} (on F29, videosaur rows) & \texttt{P4\_paired\_dissociation} \\
Readout floor on matched visible patches (\S\ref{sec:permanence}) & \texttt{P5} & \texttt{P5\_readout\_calibration\_*} (3 scales $\times$ random/boundary) \\
Identity-shuffle endpoint for VideoSAUR (\S\ref{sec:permanence}) & \texttt{P6} & \texttt{P6\_videosaur\_endpoint\_*} (3 seeds, untrained arm) \\
Positive control by event frame (\S\ref{sec:permanence}) & \texttt{P10} (on \texttt{videosaur}, \texttt{P6} rows) & \texttt{P10\_videosaur\_lag\_strata} \\
Calibrated violation of expectation, six models (Appendix~\ref{app:metric}) & \texttt{P11}--\texttt{P14} & \texttt{P11\_calibrated\_voe\_*}, \texttt{P12}--\texttt{P14\_calibrated\_voe\_*} \\
Predictor hidden layers (Appendix~\ref{app:metric}) & \texttt{P15} & \texttt{P15\_predictor\_layers\_*} (3 scales) \\
Paired fine-tuning (\S\ref{sec:fix}) & \texttt{P16} & \texttt{P16\_paired\_OE\_*}, \texttt{P16\_summary} \\
Untrained-predictor trace control (\S\ref{sec:fix}) & \texttt{P17} & \texttt{P17\_untrained\_trace\_*} \\
Recognition-gating control (null) & \texttt{phaseF26} & \texttt{phaseF26\_recognition\_gate} \\
Statistics hardening & \texttt{P2} & \texttt{P2\_stats\_hardening}, \texttt{stats\_cosine/relative} \\
\bottomrule
\end{longtable}}

\section{Metric details}

\begin{figure}[ht]
  \centering
  \includegraphics[width=\linewidth]{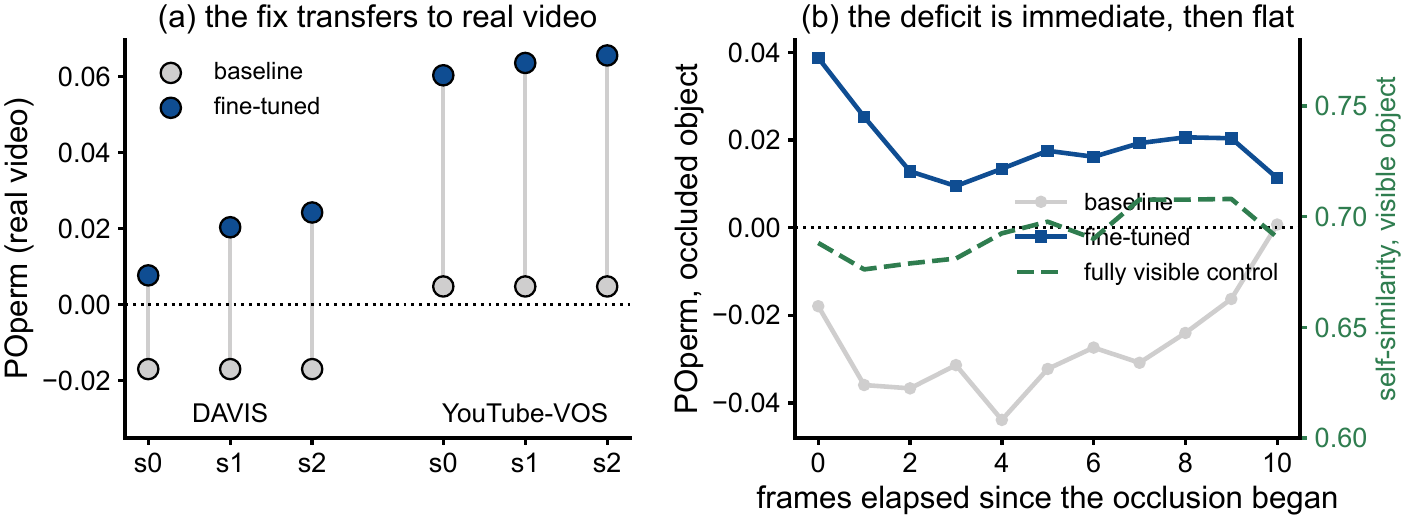}
  \caption{\textbf{(a)} The fix transfers to real video with pasted controlled occluders: 2 domains $\times$ 3 seeds, every run positive and significant, with the DAVIS baseline negative and the YouTube-VOS baseline at zero. \textbf{(b)} Within an occlusion event the baseline deficit is at full size at onset and then drifts slightly toward recovery (Appendix~\ref{app:metric}), not a forgetting curve, while the fine-tuned model stays positive throughout; a fully visible control object measured over the same frames (right axis) shows no decay, which makes the effect occlusion-specific. Bins with fewer than 150 events are dropped.}
  \label{fig:transfer}
\end{figure}

\paragraph{Depth, duration and time course at scale.} At scale ($n{=}640$) the baseline deficit splits into an occlusion-\emph{depth} term and a \emph{duration} term (Table~\ref{tab:depthdur}). They are additive and independent: no interaction, no mediation through fragment recognisability (partial $=+0.040$), no gating (high-recognisability $-0.206$ against low $-0.143$)\ec{S}; an earlier two-channel account built on $n{=}53$ dissolved at 12$\times$ the sample (Appendix~\ref{app:honesty}). Within an event the deficit does not deepen frame by frame. It is at full size at onset and then drifts slightly \emph{toward} recovery ($+\num{0.0017}$ per frame bin, 90\% CI [$+.0011$,$+.0024$]), while a fully visible control object over the same frames stays flat (slope $-3\times10^{-5}$, CI spanning zero). This is occlusion-specific, not a forgetting curve\ec{E} (Figure~\ref{fig:transfer}b).
\label{app:metric}

\paragraph{Distance readouts.} With $u$ the prediction under ablation and $v$ the prediction under the
full context at the same target token, the cosine readout is $1-\cos(u,v)$ and the relative readout is
$\lVert u-v\rVert / \lVert v\rVert$; both are scale-free, which is what makes $L$ comparable across model
widths. The two give different absolute values and the same ordering: on the pilot set the trained model
is $L=\num{0.229}$ [.187,.283] under cosine and $\num{0.428}$ [.394,.462] under relative, with a per-clip
rank agreement of Spearman $\num{0.93}$; the unnormalized raw readout gives $\num{0.426}$ [.394,.459].
The untrained network is at $\num{1.001}$, $\num{1.000}$ and $\num{1.000}$ under the three readouts, so
the endpoint does not depend on the choice.

\paragraph{Linear probe.} For a feature $\mathbf{x}$ and the clip's object templates
$\mathbf{t}_g=\bar{\mathbf{e}}(\{i:\mathrm{obj}(i)=g\})$ over its attributed objects $g$,
\[
p_W(g\mid\mathbf{x}) \;=\; \operatorname{softmax}_g\!\big(\cos(W\mathbf{x},\mathbf{t}_g)/\theta\big),
\]
with $W\in\mathbb{R}^{d_e\times d_e}$ ($d_e$ the encoder width) initialised at the identity and the temperature $\theta$ learned from $0.1$. It is
trained by cross-entropy to name the object of visible tokens (at most 300 per clip) in one half of the clips
and tested on the other half, two folds, so every clip is tested once. On held-out visible tokens its top-1
is the visible accuracy of \S\ref{sec:permanence}; at an event it scores
$p_W(A\mid\mathbf{f})-p_W(\mathrm{occ}\mid\mathbf{f})$ with $\mathbf{f}=\mathbf{f}(\mathrm{occ}(A))$ and
$\mathrm{occ}$ the object most often attributed within $\mathrm{occ}(A)$.

\paragraph{Violation-of-expectation readout.} Painting an object out replaces its visible pixels with a background
plate, the per-pixel temporal median over the frames in which that pixel shows background (the camera is
static), so pixels outside the object are untouched. In the original world O and the departure world, where $A$
never returns, let $R_A$ be $A$'s visible tokens after its last occluded time bin in O and
$P=\{i:t_i<\min_{i'\in R_A}t_{i'}\}$ the strictly earlier context. With $\sigma_w=1-\mathrm{mean}_{i\in R_A}\cos\big(\mathrm{pred}_w(P)_i,\mathbf{e}^{w}_i\big)$
the surprise in world $w$, the readout is $\sigma_{\mathrm{dep}}-\sigma_{\mathrm{O}}$, positive when the model expected $A$
back; it is scored on the primary event of each clip with $|R_A|\ge2$ and $|P|\ge8$.
\emph{Calibration.} In the departure world the target at $R_A$ is background, which may be easier to predict than $A$ reappearing. The control paints out a never-occluded object $B$ (no token of its amodal extent attributed to another object) from $A$'s onset frame, scores it on $R_B$, $B$'s tokens in the same predicted bins, with the same context, and reports $(\sigma^A_{\mathrm{dep}}-\sigma^A_{\mathrm{O}})-(\sigma^B_{\mathrm{dep}}-\sigma^B_{\mathrm{O}})$ for the control nearest to $A$ in $|R|$. Each model is scored where it predicts, on the same events: V-JEPA2's predictor features; VideoMAE's masked reconstruction of every token from $A$'s re-emergence bin on (normalized-pixel error); CogVideoX's one-step denoised fill of the latent frames from re-emergence on, all of them replaced by noise; VideoSAUR's slot predictor, as the correction its predicted state for $A$'s slot needs on the re-emergence frame (its decoder target follows only patches visible in the previous frame and cannot express a return). Table~\ref{tab:voe}.

\begin{table}[ht]
\caption{\textbf{Calibrated violation of expectation.} Clip means with bootstrap 95\% CIs; $n$ is clips scored / clips with an admissible control. Before calibration every foundation model scores negative; calibrated, none differs from zero. VideoSAUR, whose slot state keeps the hidden object, is \emph{less} surprised by $A$'s non-return than by $B$'s removal, so this readout does not detect maintenance even where it is present and cannot adjudicate the cross-model gap. $^{*}$Retrained with the paper's recipe on the 38 recoverable fine-tuning clips; its uncalibrated change ($+0.037$) reproduces the paper's ($+0.033$).}
\label{tab:voe}
\centering\footnotesize
\setlength{\tabcolsep}{4pt}
\begin{tabular}{llccc}
\toprule
Model & readout space & $n$ & uncalibrated & calibrated \\
\midrule
V-JEPA2-L & predictor features & 96 / 33 & $-0.021$ [$-.028$,$-.014$] & $-0.008$ [$-.021$,$+.005$] \\
V-JEPA2-L, fine-tuned$^{*}$ & predictor features & 96 / 33 & $+0.016$ [$+.011$,$+.021$] & $-0.001$ [$-.010$,$+.009$] \\
V-JEPA2-H & predictor features & 96 / 33 & $-0.024$ [$-.031$,$-.016$] & $-0.001$ [$-.021$,$+.019$] \\
V-JEPA2-g & predictor features & 96 / 33 & $-0.030$ [$-.039$,$-.021$] & $-0.007$ [$-.027$,$+.011$] \\
CogVideoX-2b & denoised latent & 80 / 29 & $-0.024$ [$-.031$,$-.018$] & $+0.001$ [$-.015$,$+.017$] \\
VideoMAE-L & masked pixels & 80 / 15 & $-0.057$ [$-.095$,$-.022$] & $+0.069$ [$-.036$,$+.189$] \\
VideoSAUR & slot-state correction & 52 / 37 & $+0.002$ [$-.006$,$+.011$] & $-0.020$ [$-.033$,$-.007$] \\
\bottomrule
\end{tabular}
\end{table}

\paragraph{Trace readouts.} The baseline trace of \S\ref{sec:fix} is read four ways (V-JEPA2-L, 109 paired events), each as the
original-minus-erased difference of a cosine to $\mathbf{t}_A$: the predictor's fill $\mathbf{f}(\mathrm{occ}(A))$
($+\num{0.019}$), the encoder feature at $\mathrm{occ}(A)$ ($+\num{0.016}$), and the pooled ($+\num{0.012}$) and
best-matching ($+\num{0.036}$) encoder tokens outside $A$'s extent in the occluded time bins, which are
pixel-identical across the two worlds.

\paragraph{Predictor hidden layers.} To ask whether $A$ is carried inside the predictor and overwritten only at its
output, forward hooks read every layer of the V-JEPA2 predictor (input embedding, 12 blocks, projected output) at
$\mathrm{occ}(A)$, with templates from the same layer's states at masked visible tokens, on all 632 occlusion events
of the 123 at-scale clips. Three readouts are taken per layer. The first is the contrast to $A$ minus the occluder
(POperm at that layer). The second is the visible-object probe of \S\ref{sec:permanence}. The third is the most
generous readout, the same probe trained to name the hidden object from occluded-token states on half the clips
and tested on the other half. Each readout is also taken in the erased-history world, whose difference from the
original isolates what depends on $A$'s history, because a probe can learn to avoid the occluder and so name $A$
above chance without any information about it. Table~\ref{tab:layers} summarises. The contrast is negative at
every layer of every scale, and the visible-object probe names the occluder more often than $A$ in 38 of the 39
layers that carry content. The hidden-object probe names $A$ more often than the occluder, but almost as often
where $A$ never existed, and its history-dependent part is small at every depth, so no layer holds the hidden
object in a form the output then discards.

\begin{table}[ht]
\caption{\textbf{Predictor hidden layers.} 632 events, 123 clips per scale; top-1 chance is $0.15$. Contrast: the
highest value of $A$ minus occluder over the 13 content-carrying layers. Visible-object probe: layers in which it
names the occluder more often than $A$ (the exception is H's first block, $0.30$ vs.\ $0.29$, where the probe's
visible accuracy is $0.53$). Hidden-object probe: top-1 rate of naming $A$ at the output in the original and the
erased world, and the history-dependent part (original minus erased) at the output and its largest value over
blocks 1--12; $^{\dagger}$not significant ($p{=}.07$).}
\label{tab:layers}
\centering\footnotesize
\setlength{\tabcolsep}{4pt}
\begin{tabular}{lccccc}
\toprule
 & contrast & visible-object probe & hidden-object probe & \multicolumn{2}{c}{history-dependent part} \\
\cmidrule(lr){5-6}
Model & (max over layers) & occluder $>$ $A$ & $A$ rate, O / E & output & max over blocks \\
\midrule
V-JEPA2-L & $-0.001$ & 13 / 13 & $0.45$ / $0.39$ & $+0.069$ & $+0.055$ (block 12) \\
V-JEPA2-H & $-0.000$ & 12 / 13 & $0.38$ / $0.36$ & $+0.024^{\dagger}$ & $+0.044$ (block 4) \\
V-JEPA2-g & $-0.002$ & 13 / 13 & $0.44$ / $0.41$ & $+0.034$ & $+0.040$ (block 2) \\
\bottomrule
\end{tabular}
\end{table}

\paragraph{Paired fine-tuning.} The fix of \S\ref{sec:fix} trains the predictor, in the original world only, to
fill $\mathrm{occ}(A)$ with $\mathbf{t}_A$. Paired fine-tuning adds the erased world of the same event, in which
the target at $\mathrm{occ}(A)$ is the encoder feature there, the occluder. The loss per event is therefore
$[1-\cos(\mathbf{f}_{\mathrm{O}},\mathbf{t}_A)]+\lambda\,[1-\cos(\mathbf{f}_{\mathrm{E}},\bar{\mathbf{e}}_{\mathrm{E}}(\mathrm{occ}(A)))]$
with $\lambda=1$, the subscripts naming the world. Because the hidden region is pixel-identical in the two
worlds, only $A$'s evidence elsewhere in the clip can separate the two targets. Everything else follows the fix
(the 38 recoverable fine-tuning clips, two epochs, learning rate $10^{-4}$, predictor only), both conditions
start from the released predictor, and the readouts are those of \S\ref{sec:fix} on the 123 at-scale clips,
with three seeds for L, one seed each for H and g. Table~\ref{tab:paired} gives the result. The original-minus-erased fill difference rises
over the single-world fix by $+0.002$ [$+.0002$,$+.004$] for L, $+0.003$ [$+.001$,$+.005$] for H and $+0.002$ [$-.0001$,$+.004$] for g, under 3\% of the fix's own gain, whereas the
fill's contrast between $A$ and the occluder falls by about $0.09$ in both worlds. Identification follows the fill.
The occluder is identified more often in both worlds and $A$ less often in both, more so where $A$ never
existed, so the identification gap widens by $+0.029$ (L, $p{=}.06$), $+0.052$ (H) and $+0.008$ (g, $p{=}.73$). A uniform shift can widen that gap by
moving different numbers of events across the decision boundary in the two worlds, as in \S\ref{sec:fix}, so
the fill difference, which has no boundary, is the measurement of history dependence here. The calibrated
violation-of-expectation readout does not change.

\begin{table}[ht]
\caption{\textbf{Paired fine-tuning.} Predictor-only fine-tuning in the original world only (single, the fix of
\S\ref{sec:fix}) or on both worlds of every training event (paired). For V-JEPA2-L the columns give means over
three seeds and the seed-averaged paired-minus-single difference, and for H and g the difference from one seed.
Differences are per clip, with bootstrap 95\% CIs over 123 clips (fill), 122 (identification, all events) and 33 (calibrated VoE, Table~\ref{tab:voe}).
Fill rows are cosines at $\mathrm{occ}(A)$, identification rows are rates of $\hat{o}_e$, and the gains of the
fix itself are in Table~\ref{tab:worldgain}.}
\label{tab:paired}
\centering\footnotesize
\setlength{\tabcolsep}{3.5pt}
\resizebox{\linewidth}{!}{%
\begin{tabular}{lccccc}
\toprule
 & \multicolumn{3}{c}{V-JEPA2-L} & V-JEPA2-H & V-JEPA2-g \\
\cmidrule(lr){2-4}\cmidrule(lr){5-5}\cmidrule(lr){6-6}
Readout & single & paired & paired $-$ single & paired $-$ single & paired $-$ single \\
\midrule
Fill, original minus erased & $0.022$ & $0.024$ & $+0.002$ [$+.0002$,$+.004$] & $+0.003$ [$+.001$,$+.005$] & $+0.002$ [$-.0001$,$+.004$] \\
Fill, cosine to $\mathbf{t}_A$, original & $0.872$ & $0.839$ & $-0.033$ [$-.043$,$-.024$] & $-0.035$ [$-.045$,$-.025$] & $-0.031$ [$-.040$,$-.022$] \\
Fill, cosine to $\mathbf{t}_A$, erased & $0.850$ & $0.815$ & $-0.035$ [$-.045$,$-.026$] & $-0.038$ [$-.047$,$-.029$] & $-0.033$ [$-.042$,$-.024$] \\
Fill, $A$ minus occluder, original & $0.062$ & $-0.030$ & $-0.092$ [$-.107$,$-.078$] & $-0.091$ [$-.108$,$-.075$] & $-0.095$ [$-.114$,$-.080$] \\
Fill, $A$ minus occluder, erased & $0.045$ & $-0.049$ & $-0.094$ [$-.109$,$-.080$] & $-0.094$ [$-.110$,$-.079$] & $-0.095$ [$-.111$,$-.079$] \\
Identifies $A$, original & $0.456$ & $0.406$ & $-0.050$ [$-.074$,$-.024$] & $-0.067$ [$-.110$,$-.023$] & $-0.070$ [$-.106$,$-.034$] \\
Identifies $A$, erased & $0.288$ & $0.210$ & $-0.078$ [$-.108$,$-.047$] & $-0.118$ [$-.158$,$-.081$] & $-0.077$ [$-.115$,$-.040$] \\
Identifies the occluder, original & $0.401$ & $0.521$ & $+0.120$ [$+.091$,$+.149$] & $+0.123$ [$+.074$,$+.168$] & $+0.124$ [$+.083$,$+.163$] \\
Identification gap & $0.168$ & $0.196$ & $+0.029$ [$+.0001$,$+.058$] & $+0.052$ [$+.014$,$+.091$] & $+0.008$ [$-.033$,$+.053$] \\
Calibrated VoE & $-0.004$ & $-0.001$ & $+0.002$ [$-.003$,$+.008$] & $-0.005$ [$-.012$,$+.002$] & $+0.000$ [$-.008$,$+.008$] \\
\bottomrule
\end{tabular}}
\end{table}
\paragraph{Positive control by event frame.} Of the 117 audited VideoSAUR events, 44 sit at frame 1, 33 at
frame 2, 22 at frames 3--4 and 18 at frame 5 or later. By stratum, $\mathrm{POperm}_{\mathrm{slot}}$ is
$+\num{0.251}$ [$+.201$,$+.304$], $+\num{0.285}$ [$+.233$,$+.334$], $+\num{0.254}$ [$+.174$,$+.333$] and
$+\num{0.243}$ [$+.166$,$+.308$] (17 clips in the last), each $p<10^{-4}$. The margin over the identity-shuffle
endpoint, per seed, is $+0.30$ to $+0.34$ in the first three strata and $+\num{0.242}$, $+\num{0.230}$,
$+\num{0.234}$ at frame 5 or later ($p\le.0002$). The self term $\cos(\mathbf{s}_A^{(t)},\bar{\mathbf{s}}_A)$ is
\num{0.88}--\num{0.93} in every stratum. Script \texttt{P10\_videosaur\_lag\_strata}, stored rows only.

\paragraph{Difference form.} $\mathrm{SI}=D[A,A]-\mathrm{mean}_{B\ne A}D[A,B]$ is reported alongside $L$
in every artifact. SI has no ratio bias and no denominator instability, and it agrees in sign with $L$
in every setting; $L$ is the headline because it is dimensionless and its endpoints are interpretable.

\paragraph{Why the endpoints exceed 1.} $L$ averages per-object ratios $X_A/Y_A$, where
$X_A=\mathrm{mean}_{B\ne A}D[A,B]$ and $Y_A=D[A,A]$. Under label shuffling no object is special, so
$\mathbb{E}X_A=\mathbb{E}Y_A=\mu$, but the denominator is small and noisy; for $Y_A$ independent of $X_A$,
Jensen's inequality gives $\mathbb{E}[X_A/Y_A]=\mu\,\mathbb{E}[1/Y_A]>1$. If further $Y_A$ is gamma-distributed
with shape $a$ and scale $\mu/a$, so that its coefficient of variation is $\nu=a^{-1/2}$, then
$\mathbb{E}[1/Y_A]=a/\big((a-1)\mu\big)$ and
\[
\mathbb{E}\!\left[\frac{X_A}{Y_A}\right] \;=\; \frac{a}{a-1} \;=\; \frac{1}{1-\nu^{2}}, \qquad a>1 .
\]
A coefficient of variation of 0.2--0.45 gives 1.04--1.25; inverted, the measured shuffle endpoints (1.03--1.16,
Table~\ref{tab:modularity}) correspond to $\nu=0.17$--$0.37$. The per-object matrices from which $\nu$ could be
measured directly were not stored, so this is a consistency check rather than a fit. The untrained endpoint has a stabler
denominator and lands at $\num{1.001}$. The bias moves endpoints up, never the trained value down, so
every ``far below the endpoint'' statement in the paper is conservative.

\section{Attribution-quality audit}
\label{app:audit}

\begin{figure}[ht]
  \centering
  \includegraphics[width=\linewidth]{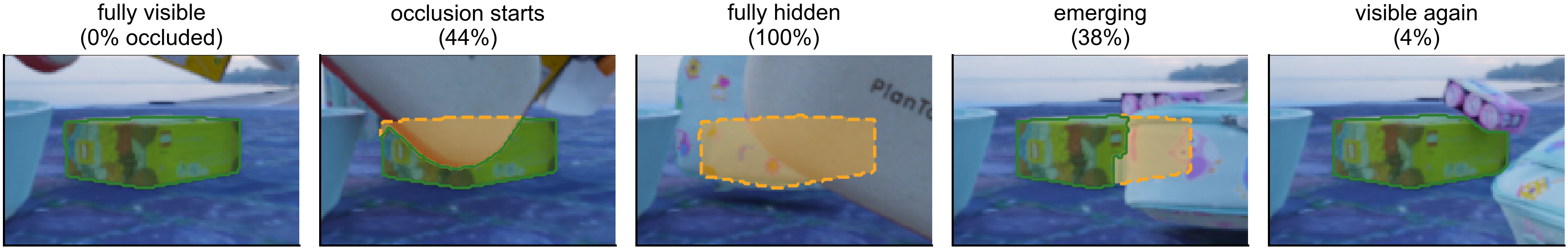}
  \caption{One real occlusion event (MOVi-MC-AC, cropped to the event region). Green outline: the visible part of object $A$. Orange dashed: $A$'s amodal ground-truth extent while it is hidden, the tokens we remove from the context and ask the predictor to fill. Percentages give the fraction of $A$'s amodal mask that is covered. Events of this shape supply the 640 occlusion events used at scale.}
  \label{fig:event}
\end{figure}

Token attribution keeps a token only if one object covers at least $\tau$ of its patch-tubelet. On MOVi
this assigns \num{11.0}\% of tokens on average (range 2.4--27.9\%; 901 of 8192 tokens per clip belong to
some object, of which the strictly pure patches are \num{6.2}\%), with a mean of 45 tokens (median 30) for the
smallest object in a clip. Low coverage costs statistical power and cannot manufacture object
selectivity, because unassigned tokens enter neither the ablation set nor the targets.

$L$ is stable across the threshold: $\tau=0.5/0.7/0.9$ gives $\num{0.229}/\num{0.262}/\num{0.283}$
(n${=}55/54/51$ clips, overlapping CIs), so the mild increase tracks the shrinking token budget. Small
objects are not driving the result: restricting to the four largest objects per clip gives
$\num{0.228}$ [.172,.304] against $\num{0.229}$ for all objects. For the permanence readout the
visible-patch control is the corresponding check: masking a visible patch of the target object yields a
fill similarity of \num{0.80} to that object against \num{0.75} at occluded positions for V-JEPA2-L, an ordering
held by every trained model tested, so the readout can express ``fills the object'' when the evidence is there.

\section{Statistics protocol}

\paragraph{Domain reversal.} Reversing the domains tests the remaining alternative, that VideoSAUR wins because MOVi is its training
distribution: real video with pasted occluders is in-domain for the foundation model and out-of-domain for
VideoSAUR. The signs hold, with VideoSAUR at $+\num{0.106}$ on YouTube-VOS and $+\num{0.094}$ on DAVIS
(11 and 9 events, mask readout still negative) while the foundation model still forgets. This is directional
support and not a main anchor. Out-of-domain binding fails on about 80\% of clips, so VideoSAUR's
real-video column is conditional on binding success while the foundation model's is not, and both DAVIS arms
fail the correction of Appendix~\ref{app:stats} at $q{=}0.05$. On the foundation-model side DAVIS is a positive instance and YouTube-VOS a null ($+0.005$, $p{=}.65$), and
a direct two-sample test does not separate them (diff $=-0.022$, $p{=}0.12$, CI [$-.047$,$+.004$]), so we
claim no domain dependence\ec{S}.
\label{app:stats}

Clips are the unit of analysis. Every $p$ value in the paper is a clip-clustered permutation test with at least
$5\times10^3$ draws ($10^4$ except one duration analysis whose $p$ we do not quote): objects and events are aggregated within a clip first, and the sign or label permutation is
applied at the clip level. Confidence intervals are cluster bootstraps over clips (2000 resamples).
Correlations reported across objects are de-pseudo-replicated by aggregating within clip before ranking.
The partial correlations of \S\ref{sec:modularity} and \S\ref{sec:fix} are the exception: they are computed on token
rows or events with cluster-bootstrap intervals, and Table~\ref{tab:depthdur} gives clip-aggregated values beside
the event-level ones.
Written out, with $x_j$ the within-clip mean of a per-event quantity over $J$ clips and $\bar x=\frac1J\sum_j x_j$,
the one-sample test is a two-sided sign flip,
\[
p \;=\; \frac{1}{N}\sum_{b=1}^{N}\mathbf{1}\!\left[\,\Big|\frac{1}{J}\sum_{j=1}^{J}\varepsilon^{(b)}_j x_j\Big|\ge|\bar x|\,\right],
\qquad \varepsilon^{(b)}_j \overset{\text{iid}}{\sim}\mathrm{Unif}\{-1,+1\},
\]
and a count of zero is written $p<10^{-4}$ or $p\le10^{-4}$ for $N=10^4$ (the P-series scripts use
$(\text{count}+1)/(N+1)$ instead); correlation and two-sample tests permute
labels instead of signs. Intervals are percentile intervals of the statistic recomputed on clips drawn with
replacement. A partial Spearman correlation regresses the ranks of each variable on the rank of the
controlled one by least squares and correlates the residuals.
An early version of this project reported object-level $p$ values; the correction moved that headline
from $p{=}0.0002$ to $p{=}0.012$ on the run it was measured on, and is entry 5 of
Appendix~\ref{app:honesty}. The equivalent clip-clustered value for the run reported here is
$p{=}\num{0.010}$ (Table~\ref{tab:permanence}).

\paragraph{Protocol variants of the false-report test.} Three variants were run: the primary event of
each clip with candidates from the whole clip (122 events), the same with cover-template candidates (122),
and every event with whole-clip candidates (639 events / 122 clips). The paper reports the last. After
fine-tuning, the rate of naming the erased object falls $.434\to.352$ and $.434\to.328$ in the two
primary-event variants and moves $.311\to.316$ event-level ($-0.009$ clip-level) in the reported one, so
the choice does not favour the claim.

\paragraph{Depth and duration.} Table~\ref{tab:depthdur} gives every partial Spearman behind
\S\ref{sec:fix} at both sample sizes. These intervals use 5000 clip resamples, not 2000. Clip aggregation
moves the duration terms of the gain by at most $0.03$; it moves the other terms further, and at 56 events
it flips the sign of the depth term of the gain, whose interval contains zero either way. At 56 events
neither baseline term excludes zero, so the baseline decomposition in \S\ref{sec:fix} rests on the
640-event set alone and carries class \ec{E}.

\begin{table}[ht]
\caption{Partial Spearman of V-JEPA2-L's permanence readout on each occlusion axis, controlling the other,
for the baseline, the fine-tuning gain and the model after fine-tuning. Depth: mean fraction of $A$
covered in the time bins where it is occluded. Duration: fraction of $A$'s time bins in which it is
occluded at all. Event-level estimate with cluster-bootstrap 95\% CI, then the clip-aggregated estimate.
Artifacts: \texttt{P8\_depth\_duration\_decomposition}, which reproduces \texttt{F35\_cluster\_sensitivity}
for the gain and the post-fix rows.}
\label{tab:depthdur}
\begin{center}
\footnotesize
\setlength{\tabcolsep}{3.5pt}
\begin{tabular}{llcccc}
\toprule
 & & \multicolumn{2}{c}{640 events / 123 clips} & \multicolumn{2}{c}{56 events / 14 clips} \\
state & axis & event [CI95] & clip & event [CI95] & clip \\
\midrule
baseline  & duration & $-0.128$ [$-.214$,$-.039$] & $-0.207$ & $-0.194$ [$-.443$,$+.097$] & $-0.115$ \\
          & depth    & $-0.203$ [$-.281$,$-.126$] & $-0.240$ & $-0.126$ [$-.439$,$+.216$] & $-0.077$ \\
gain      & duration & $-0.324$ [$-.393$,$-.251$] & $-0.345$ & $-0.345$ [$-.535$,$-.108$] & $-0.374$ \\
          & depth    & $+0.045$ [$-.028$,$+.122$] & $+0.024$ & $-0.014$ [$-.279$,$+.230$] & $+0.245$ \\
after fix & duration & $-0.577$ [$-.638$,$-.512$] & $-0.710$ & $-0.713$ [$-.811$,$-.519$] & $-0.810$ \\
          & depth    & $-0.219$ [$-.298$,$-.136$] & $-0.346$ & $-0.224$ [$-.498$,$+.089$] & $-0.124$ \\
\midrule
\multicolumn{2}{l}{Spearman(duration, depth)} & \multicolumn{2}{c}{$+0.225$} & \multicolumn{2}{c}{$+0.315$} \\
\bottomrule
\end{tabular}
\end{center}
\end{table}

\paragraph{Multiplicity.} The paper reports 42 tests. They are not exchangeable, spanning different readouts,
corpora and model families, so we do not apply one global correction; instead every claim carries its
evidence class, and headline claims additionally carry a scale replication or a multi-seed check. We do
report one correction in full. Over the 16 tests that carry a headline or a control claim,
Benjamini--Hochberg \citep{benjamini1995fdr} at $q{=}0.05$ has critical $p{=}.036$ and 12 of the 16 survive; at $q{=}0.10$ the
critical value is $.070$ and 15 do. No claim in this paper rests on any of the four that fail, and we
flag them in place rather than dropping them: DAVIS real baseline ($p{=}.046$), the DAVIS vector arm
($.052$), the CogVideoX probe ($.070$) and the amplifier event-test ($.176$; \S\ref{sec:fix}). Each is reported in the
text as directional, and each supports a claim that a replicated result already carries. Restricted to the eight permanence tests of
Table~\ref{tab:permanence}, the correction changes no verdict: the five $p{<}10^{-4}$ rows stay at
adjusted $1.6{\times}10^{-4}$, V-JEPA2-L's $p{=}.010$ becomes $.013$, and the two null rows stay null
(adjusted $.469$).

Multi-seed families report per-seed values and the spread; $p$ values are not pooled across seeds that
share an evaluation set, because those tests are not independent. Where a per-seed test is underpowered
(the pilot downstream evaluation at 14 clips gives $p=.043/.084/.063$) the paper cites the at-scale test
instead and uses the seeds only for stability.

\section{Honest corrections}
\label{app:honesty}
Every claim withdrawn during this project, what killed it, and what replaced it. Two of these were found
by controls we designed against our own headline results (rows 9 and 11), two by re-auditing old
scripts after an unrelated confound turned up (rows 10 and 12), one by reading the positive control's
implementation (row 16), one by an audit that traced every reported number back to its producing script (row 17), one by re-running a stored result under a fixed
seed (row 18), three by reading the producing code and artifacts line by line while preparing
follow-up experiments (rows 19--21), one by writing every estimator out against its code (row 22), three
by re-reading the earlier reviews against the text (rows 23--25), one by a final consistency pass (row 26), and
one raised in review (row 27).

{\footnotesize
\setlength{\tabcolsep}{4pt}
\begin{longtable}{>{\raggedright\arraybackslash}p{0.04\linewidth}>{\raggedright\arraybackslash}p{0.26\linewidth}>{\raggedright\arraybackslash}p{0.30\linewidth}>{\raggedright\arraybackslash}p{0.28\linewidth}}
\caption{Every claim withdrawn during the project, what killed it, and what replaced it.}\\
\toprule
\# & Withdrawn claim & What killed it & Replacement \\
\midrule
\endfirsthead
\toprule
\# & Withdrawn claim & What killed it & Replacement \\
\midrule
\endhead
\midrule
1 & Binding measured as representation displacement & Displacement never touches the predictor & Prediction-space counterfactual \\
2 & Trained/untrained ratio $=786478\times$ & Near-zero denominator & Calibrated endpoints, $L$ 0.21 vs 1.00 \\
3 & Bijective-relabel shuffle; graying oracle endpoint & Bijection preserves the partition; graying is out of distribution, and on 12 clips the graying oracle gave $L=\num{0.334}$ [.259,.418], above the trained \num{0.214}, failing the separation gate it was built to pass & Token-level shuffle; analytic synthetic oracle \\
4 & Permanence in absolute-cosine / reappearance space & Centroid bias; scene completion drowns it & Amodal contrast against the occluder \\
5 & Object-level $p$-values & Pseudo-replication (E5: $p$ .0002 $\to$ .012) & Clip-clustered permutation \\
6 & A general synthetic-real gap & Cross-model test: a vit-L special case & Dataset difficulty; DAVIS is the hard case \\
7 & ``Modularity buffers occlusion'' ($r=-0.20$) & 8 seeds: 12\% significant; sign flips on CogVideoX & Weak trend $r\approx-0.13$, not claimed \\
8 & Gap explained by object density & Top-$K$ big-object control: $L$ 0.17--0.21 & Size and motion, not density \\
9 & Two-channel mechanism (mediation, gating) & 12$\times$ expansion ($n{=}640$) dissolves both & Additive depth $+$ duration terms \\
10 & Event-level correlations as the duration evidence & Pseudo-replication & Cluster bootstrap over clips, clip-aggregated values alongside (Table~\ref{tab:depthdur}) \\
11 & \textbf{``The fix teaches tracking''} & Erased-history counterfactual: 90--97\% of the gain in worlds without the object & History-blind prior amplifier \\
11b & ``The baseline retains zero trace'' & Same counterfactual, baseline arm: $+.025$ to $+.048$ & Subdominant trace, loses the contrast \\
12 & At-scale $n$ accounting and pairing & Filename collision: 49/640 pairs matched across clips & Re-run with parent-qualified keys; all directions survive \\
13 & ``Forgetting is domain-dependent'' & Difference-of-significance fallacy; direct test $p{=}0.12$ & DAVIS positive instance, YouTube-VOS underpowered \\
14 & ``The fix injects $A$-specific content'' & Position confound: the erased baseline already shows $+0.136$ & Generic object content ($A$ $+0.062$ vs.\ uninvolved $+0.047$, n.s.) \\
15 & ``The scene-level trace is learned memory'' & Untrained encoder trace was reported \emph{larger} ($+.068$ to $+.096$); rerun with the corrected cache (row 28): larger only at the hidden location ($+0.029$ vs.\ $+0.013$), not for the pooled scene readout ($+0.007$ vs.\ $+0.011$), and smaller for the best-matching scene token ($+0.010$ vs.\ $+0.036$, $p{<}10^{-4}$) & Hidden-location encoder trace is pixel leakage; part of the scene-level trace (best token) is learned; the predictor-side trace is open (row 23) \\
16 & Positive control $=+0.358$, 99.5\% of objects, content margin $+0.403$ & Frame-0 events (82\% of the set) compare the slot vector with itself: the pre-occlusion identity falls back to the current frame, so self-similarity is 1 by construction & Audited subset, $t{>}0$ only: $+\num{0.264}$ [$+.233$,$+.298$], 117 events, 97\% positive, content margin over the cross-slot floor $+\num{0.317}$; the dissociation holds with a smaller effect \\
17 & False-report rate $+0.005$, $p{=}.88$ & No test producing that $p$ exists: the script stores rates only, and the rate was event-level while our stated rule aggregates within clip first & Clip-clustered test on the same stored rows: $-\num{0.009}$, CI [$-.055$,$+.038$], $p{=}.72$, 122 clips. The claim (no hallucination) is unchanged; the sign of the point estimate is not \\
18 & Implicit in every VideoSAUR number: that a run is reproducible & Slots are drawn from \texttt{torch.randn} and the script seeded only NumPy, so the same (clip, object, frame) event moves by up to \num{0.376} between runs and the admitted count ranges 106--111 across three seeded reruns where we had reported 117 & Clip-aggregated values are stable: $+\num{0.2674}\pm\num{0.0085}$ over three slot seeds, containing the reported $+\num{0.264}$. Per-event values are not reproducible without a seed and are no longer presented as if they were \\
19 & The slot readout written as single frames, $\cos(\mathbf{s}_A^{(t)},\mathbf{s}_A^{(t_0)})-\cos(\mathbf{s}_A^{(t)},\mathbf{s}_{\mathrm{occ}}^{(t)})$ & Reading the code while building a follow-up: both references are pooled, $A$'s slot over its visible frames before $t$ and the occluder's over the frames where it is visible & The pooled form of \S\ref{sec:permanence}; every reported number was always the code's \\
20 & Duration partials labelled $-\num{0.345}$ at $n{=}640$ and $-\num{0.324}$ at $n{=}56$, and ``clip-aggregated estimates within 0.03'' & The stored cluster-sensitivity artifact has the two sample sizes the other way round, and at 56 events clip aggregation moves the depth term of the gain from $-0.014$ to $+0.245$ & Labels corrected; Table~\ref{tab:depthdur} now gives event-level, CI and clip-aggregated values at both sizes \\
21 & Occupant swap reported as $\Delta$fill $=\num{0.038}$, $p{<}10^{-4}$ & The quantity is $1-\cos$ between two fills, never negative, and the test is a symmetric sign-flip permutation, which such a quantity passes by construction & The change is reported without a $p$; the signed evidence is the drop in similarity to the original occluder ($-0.014$, $p{=}.028$) and toward $A$ ($-0.015$) \\
22 & Four definitions: the context written $\bigcup_o\mathrm{early}(o)$, the fine-tuning fill written with that context, the occlusion split described per frame, and the endpoint bias written $k/(k-1)$ with $k$ the number of objects & Writing each estimator out against its code: the context is every early-half position, background included; the fill removes only $\mathrm{occ}(A)$ from the full token set; the split is pooled over the clip; and $k$ in the bias is a gamma shape, not an object count, with the coefficient-of-variation range a simulation input rather than a measurement & The formulas of \S\ref{sec:method} and \S\ref{sec:fix} as the code computes them, and the bias derived as $1/(1-\nu^2)$ and used as a consistency check (Appendix~\ref{app:metric}). Every reported number was always the code's \\
23 & The predictor-side trace is learned: untrained difference $-0.000$, $p{=}.83$ & The untrained predictor's fill has cosine $0.02$ to every reference, so no difference could appear; the control cannot test learnedness & Whether the predictor-side trace is learned is stated as open; the hidden-location encoder trace remains pixel leakage (row 15) \\
24 & Scoring all 56 pilot clips takes under a minute per model & The logged runs took 54\,s, 81\,s and 106\,s for V-JEPA2-L, -H and -g, and they time the permanence readout, not $L$ & The logged times and what they cover \\
25 & Every endpoint of $L$ comes from the identical pipeline & The $L{=}0$ endpoint is analytic; the in-pipeline oracle failed its gate (row 3) & Untrained and shuffle endpoints in-pipeline, the oracle stated as analytic \\
26 & POperm is never significantly positive in five video foundation models & On one primary event per clip at scale, V-JEPA2-H's baseline contrast is $+0.033$ ($p{=}.007$, 109 clips, \texttt{F36\_supplement\_dd\_vith}, corrected per row 28) & Scoped to the pilot scenes; the at-scale exception is reported in \S\ref{sec:permanence} with its erased-world value, $+0.033$, which shows it does not depend on the object's history \\
27 & Related work: a surprise readout also fails for the baseline on our scenes ($-0.021$), ``so the gap is not a readout-type artifact'' & In the departure version the target at re-emergence is background, plausibly easier to predict than the object reappearing, so the score can be negative without any failure of permanence; the value was never calibrated for scene predictability (raised in review) & Calibrated for all models (Table~\ref{tab:voe}): null for every foundation model, negative for VideoSAUR, and the fine-tuning change is not specific to the hidden object \\
28 & Erased-world numbers at scale (first version): history trace $+0.039/{+0.020}/{+0.028}$, fix gain in E 96--108\% of O, history sensitivity added by the fix 0 for L and H & The erased video was cached by bare filename; pilot and ext clips reuse the names \texttt{clip\_0040}--\texttt{0055}, so 14 ext clips were scored against another clip's erased video (encoder O$-$E gap at the hidden location $0.161$ against $0.023$ elsewhere; found during the rebuttal) & The 14 clips are excluded (109 per scale): trace $+0.019/{+0.004}$ (n.s.)$/{+0.010}$, gain in E 90--97\%, added history sensitivity $+0.003$ (n.s.)$/{+0.010}/{+0.012}$; rerunning the baseline with the cache fixed gives $+0.019/{+0.004}/{+0.009}$ on all 123 clips \\
\bottomrule
\end{longtable}}

\section{Additional figures and tables}
\begin{table}[t]
\caption{Leakage ratio $L$ (lower is tighter binding). Endpoints are measured in the same setting where shown, not assumed, and the oracle is analytic (\S\ref{sec:method}); Figure~\ref{fig:modularity} plots the same values. Evidence classes as defined in \S\ref{sec:intro}.}
\label{tab:modularity}
\begin{center}
\small
\begin{tabular}{llccccl}
\toprule
Data & Model & $L$ (cos) & CI95 & $L$ (rel) & endpoint (shuffle / untr.) & class \\
\midrule
MOVi (55 clips)   & V-JEPA2-L & \textbf{0.229} & [.19,.28]   & 0.428 & 1.16 / 1.00 & \ec{R} \\
MOVi (110 fresh)  & V-JEPA2-L & 0.267 & [.226,.312] & --    & --          & \ec{R} \\
MOVi              & V-JEPA2-H & 0.404 & --          & 0.547 & --          & \ec{S} \\
MOVi              & V-JEPA2-g & 0.431 & --          & 0.560 & --          & \ec{S} \\
MOVi              & CogVideoX & 0.395 & --          & --    & 1.12 (own)  & \ec{S} \\
YouTube-VOS (49)  & V-JEPA2-L & \textbf{0.323} & [.25,.40]   & 0.536 & 1.05 (own)  & \ec{S} \\
DAVIS (48)        & V-JEPA2-L & \textbf{0.612} & [.51,.72]   & 0.728 & 1.14 / 1.00 & \ec{R} \\
DAVIS             & V-JEPA2-H & 0.518 & --          & 0.686 & --          & \ec{S} \\
DAVIS             & V-JEPA2-g & 0.573 & --          & 0.717 & --          & \ec{S} \\
DAVIS             & CogVideoX & 0.594 & --          & --    & 1.03 (own)  & \ec{S} \\
\midrule
synthetic oracle  & --        & 0.000 & --          & 0.000 & perfect-binding endpoint & \ec{S} \\
\bottomrule
\end{tabular}
\end{center}
\end{table}

\begin{table}[t]
\caption{Permanence under occlusion, in full. All rows share the corpus (MOVi-MC-AC) and the sign convention but not the space they are read in:
prediction space after context removal for V-JEPA2 and CogVideoX, slot space for VideoSAUR, encoder-side for
VideoMAE, which has no forward prediction to ablate. Levels are therefore not comparable across blocks; the
within-block signs and the paired test of \S\ref{sec:permanence} carry the claim. Event sets differ with each
model's coverage and binding filters; the artifacts mapped in Appendix~\ref{app:inventory} give the counts. CI95 is a clip-clustered bootstrap; $p$ is a clip-clustered permutation test ($10^4$ draws); probe columns are a trained linear readout, the best chance to reveal the hidden object.}
\label{tab:permanence}
\begin{center}
\footnotesize
\setlength{\tabcolsep}{2.8pt}
\begin{tabular}{lllccccl}
\toprule
Model & Paradigm & State & POperm & CI95 & clip-$p$ & probe (occ./$A$) & class \\
\midrule
V-JEPA2-L & predictive & none & $-0.024$ & [$-.042$,$-.006$] & .010 & 0.43 / 0.42 & \ec{R} \\
V-JEPA2-H & predictive & none & $+0.007$ & [$-.009$,$+.024$] & .414 & 0.48 / 0.35 & \ec{S} \\
V-JEPA2-g & predictive & none & $-0.059$ & [$-.080$,$-.038$] & $<10^{-4}$ & 0.48 / 0.38 & \ec{S} \\
CogVideoX & diffusion & none & $-0.003$ & [$-.010$,$+.005$] & .469 & 0.34 / 0.22 & \ec{S} \\
VideoMAE & masked AE & none & $-0.177$ & [$-.201$,$-.153$] & $<10^{-4}$ & -- & \ec{R} \\
\midrule
VideoSAUR movi-c & obj.-centric & per-obj. & $\mathbf{+0.264}$ & [$+.233$,$+.298$] & $<10^{-4}$ & -- & \ec{R} \\
VideoSAUR movi-e & obj.-centric & per-obj. & $+0.280$ & [$+.226$,$+.332$] & $<10^{-4}$ & -- & \ec{S} \\
VideoSAUR, mask & obj.-centric & per-obj. & $-0.261$ & [$-.335$,$-.185$] & $<10^{-4}$ & -- & \ec{R} \\
VideoSAUR, shuffled & endpoint & -- & $-0.040$ & $\pm.001$ (3 seeds) & -- & -- & \ec{R} \\
\midrule
untrained V-JEPA2-L & -- & none & $+0.002$ & [$-.001$,$+.005$] & n.s. & -- & \ec{S} \\
\bottomrule
\end{tabular}
\end{center}
\end{table}

\begin{table}[t]
\caption{Effects of occlusion-completion fine-tuning (predictor only, 22M parameters, encoder frozen). All rows are held-out clips; classes as in \S\ref{sec:intro}. Other eight-epoch rows and the
occluder-answer rate are in the stored artifacts (Appendix~\ref{app:inventory}).}
\label{tab:fix}
\begin{center}
\footnotesize
\renewcommand{\arraystretch}{0.9}
\setlength{\tabcolsep}{2.8pt}
\begin{tabular}{llccl}
\toprule
Readout & Setting & before $\to$ after & test & class \\
\midrule
POperm & 2 epochs, 3 seeds & $-0.024 \to +0.070$ & clip-$p\le.0002$ each & \ec{R} \\
POperm & 640 ev./123 clips & $\Delta = +0.072$ & clip-$p<10^{-4}$ & \ec{R} \\
POperm & causal, 122 clips & $+0.008 \to +0.031$ & clip-$p<10^{-4}$ & \ec{R} \\
POperm, $\Delta$ only & real video, $2\times3$ seeds & $\Delta+0.025$ to $+0.061$ & 6/6, $p\le.0083$ & \ec{R} \\
Identification acc. & 8 epochs, 640 ev. & $.369 \to .522$ & clip-$p<10^{-4}$ & \ec{R} \\
Leakage $L$ & 2 epochs, 3 seeds & $\Delta L = 0.000 \pm 0.012$ & n.s. & \ec{R} \\
\midrule
Fill gain, erased world & 3 model scales & $90$--$97\%$ of orig. & dd $+.003$ to $+.012$ & \ec{R} \\
False report, erased world & 639 ev., 122 clips & $-0.009$ & $p{=}.72$ & \ec{S} \\
False report, departure & 1 run, 122 clips & $.451 \to .361$ & gap to O $\times 3.2$ & \ec{S} \\
Long-occl.\ gain & dur.\ tertile 3 & $+0.033$; rew.\ $+0.025$ & $10\times$ rew.: flat, 3 seeds & \ec{R} \\
\bottomrule
\end{tabular}
\end{center}
\end{table}

\begin{figure}[t]
  \centering
  \includegraphics[width=\linewidth]{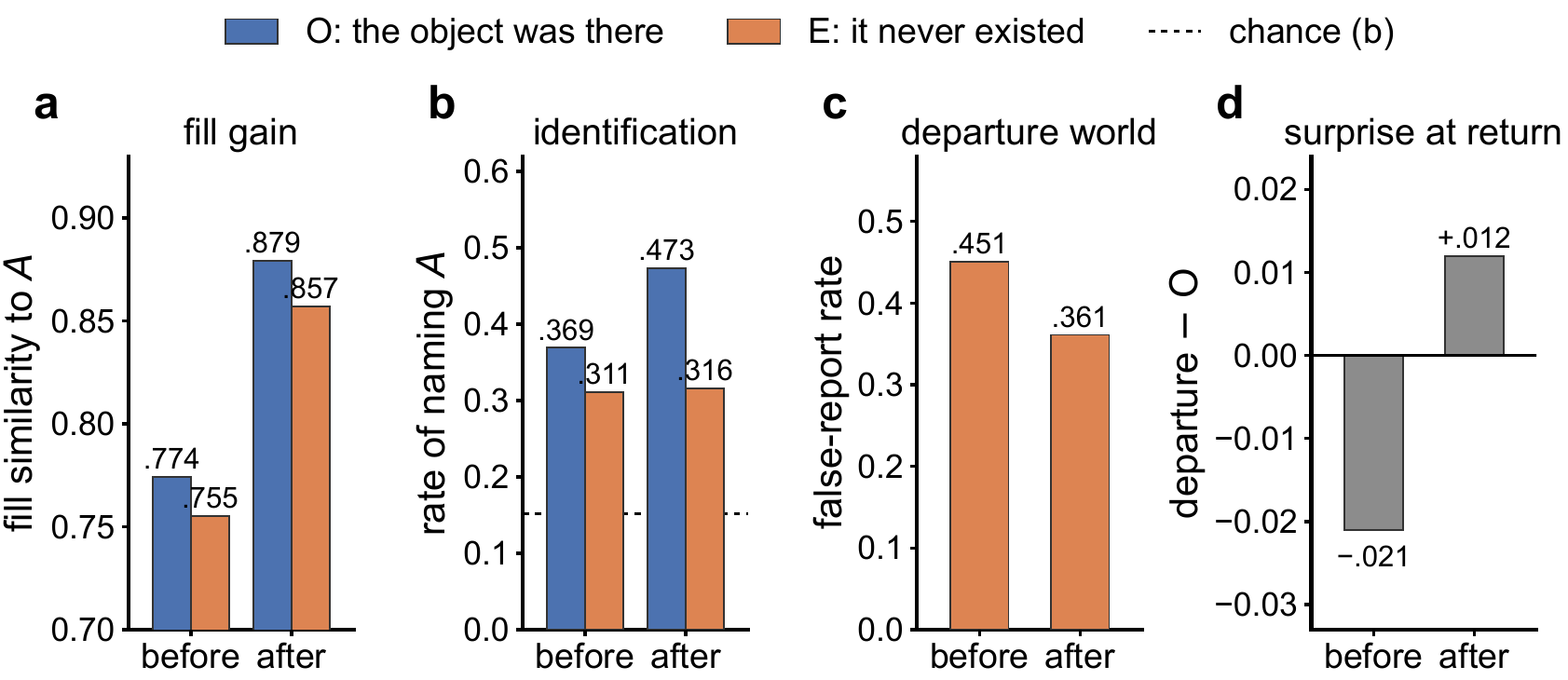}
  \caption{The fix is a prior amplifier (before/after: two epochs of occlusion-completion fine-tuning). \textbf{(a)} V-JEPA2-L, 109 paired events: fine-tuning adds the same fill similarity in the original world (O) and the erased-history world (E), so it adds no detectable history sensitivity (about a tenth of the gain at H and g, Table~\ref{tab:worldgain}); the O--E offset already in the baseline is the subdominant echo. \textbf{(b)} The task gain is evidence-conditional: correct identifications rise in O while false reports in E stay flat (dashed: chance), widening the O--E gap .058 to .156. \textbf{(c)} In the departure world the fine-tuned model reports the object \emph{less} often. \textbf{(d)} The violation-of-expectation readout, uncalibrated, turns positive; calibrated, the change is not specific to the hidden object (Table~\ref{tab:voe}). (b)--(d) use the same runs as Table~\ref{tab:fix}.}
  \label{fig:amplifier}
\end{figure}

\begin{figure}[t]
  \centering
  \includegraphics[width=\linewidth]{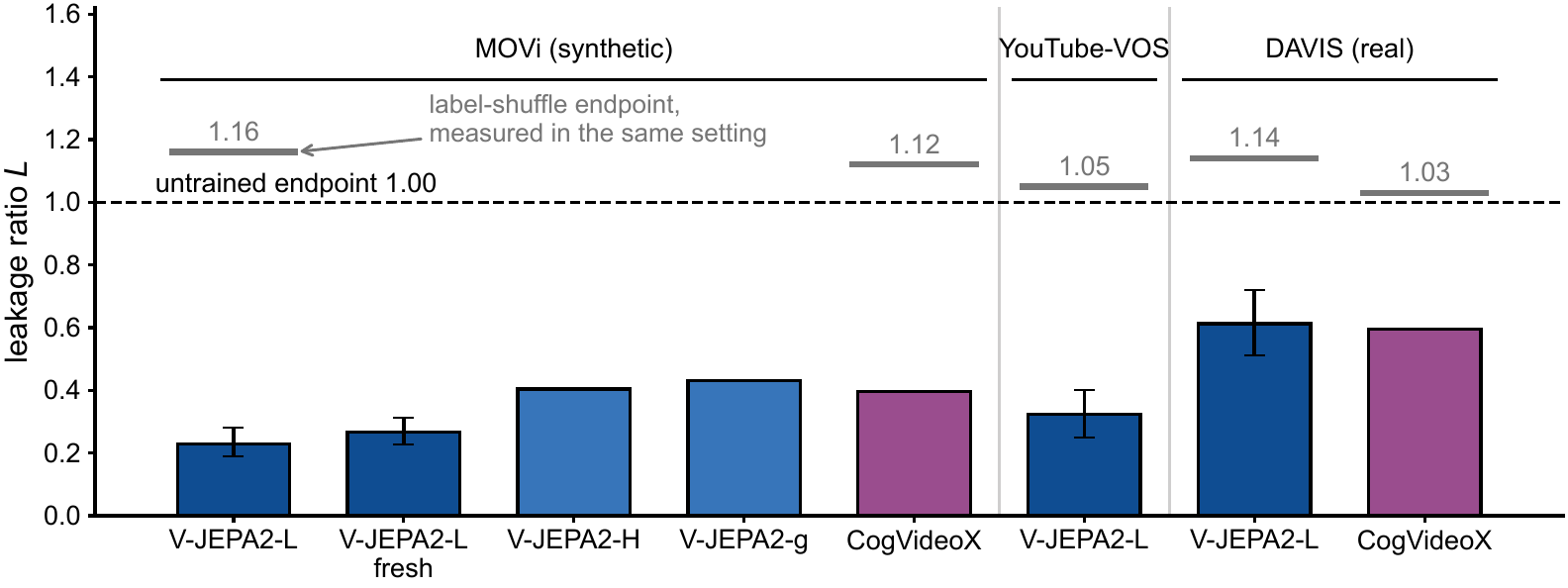}
  \caption{Object binding in prediction space. Leakage ratio $L$ (cosine readout, lower is tighter binding) with 95\% clip-bootstrap CIs where available, against calibrated endpoints: synthetic oracle $L{=}0$, untrained $L{=}1.00$, and the label-shuffle endpoint measured in each setting (grey). Every trained setting sits far below its own shuffle endpoint: in synthetic video, in two real-video datasets, and in a diffusion video model. Absolute $L$ is not comparable across paradigms (\S\ref{sec:modularity}); the within-setting separation is the claim.}
  \label{fig:modularity}
\end{figure}

\label{app:figures}

The three below are plotted from the stored artifacts by \texttt{F\_paper\_appendix\_figures.py}.

\begin{figure}[ht]
  \centering
  \includegraphics[width=\linewidth]{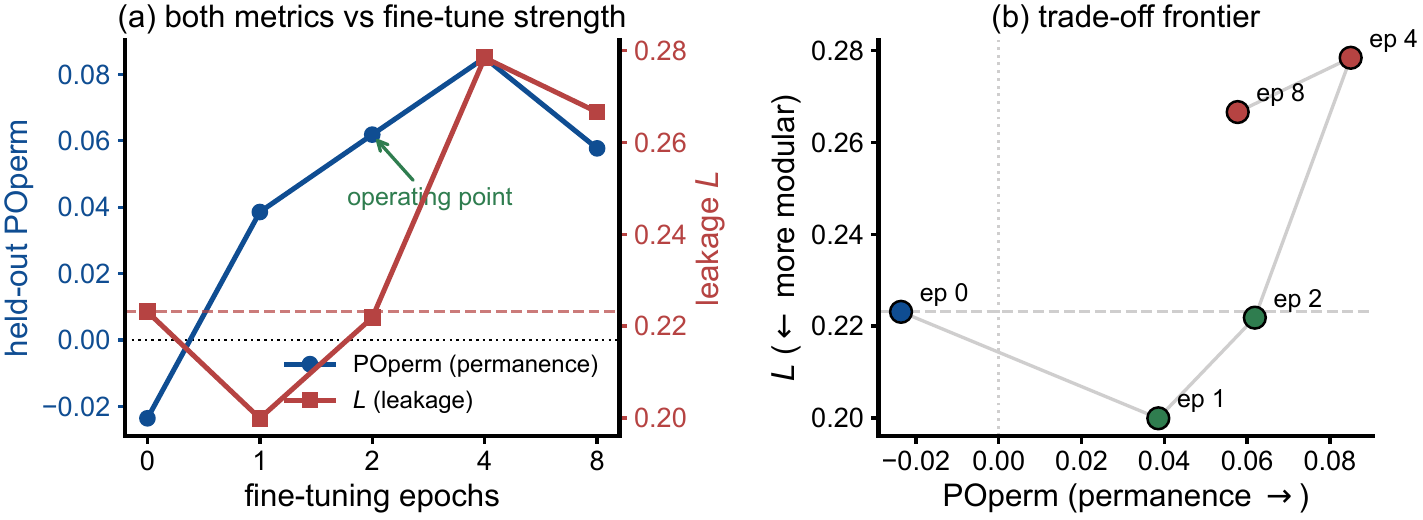}
  \caption{Inducing permanence costs binding only when the fine-tuning is pushed. \textbf{(a)} Held-out POperm (left axis) and leakage $L$ (right axis) against fine-tuning epochs; the dashed line is the baseline $L$. \textbf{(b)} The same five points as a frontier. One to two epochs buy positive permanence at $L$ at or below baseline; four epochs raise $L$ to 0.278, and by eight epochs permanence has fallen back to $+0.058$, so the extra leakage buys no further permanence. Single seed; the multi-seed check at the operating point is $\Delta L=0.000\pm0.012$ (\S\ref{sec:fix}).}
  \label{fig:tradeoff}
\end{figure}

\begin{figure}[ht]
  \centering
  \includegraphics[width=\linewidth]{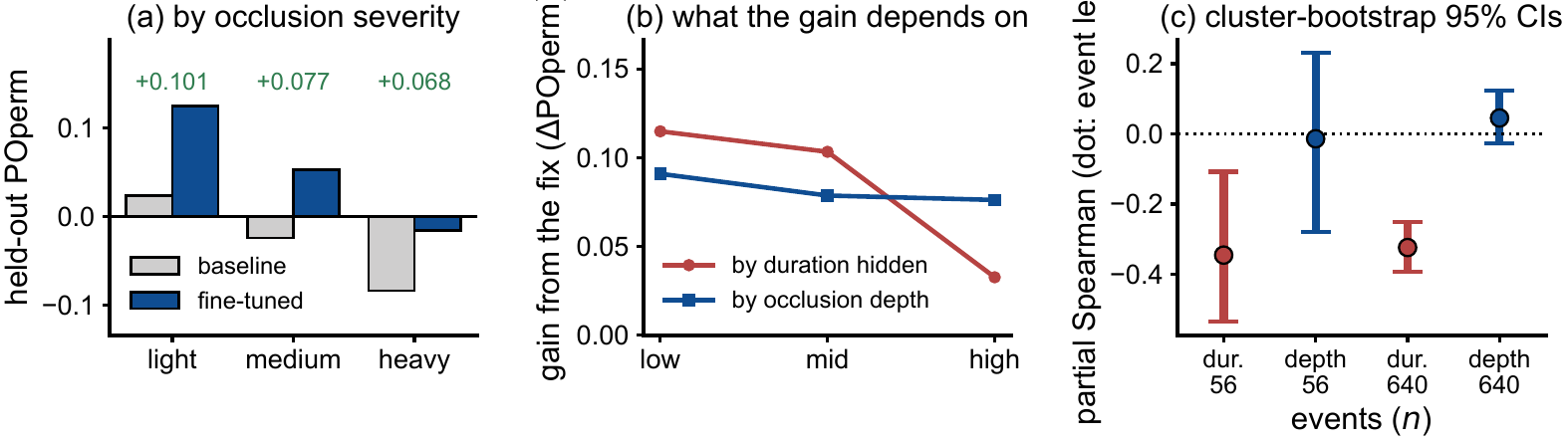}
  \caption{What the fix improves, and what it does not. \textbf{(a)} By occlusion severity, 56 events: the gain is positive in all three bins (overall clip-$p=0.0004$) and largest where the occlusion is lightest; heavy occlusions end at roughly zero. \textbf{(b)} Splitting severity into duration and depth (56 events, tertiles), the gain falls steeply across duration tertiles and is flat across depth tertiles. \textbf{(c)} Partial Spearman correlations between the gain and each axis, with cluster-bootstrap 95\% CIs at both sample sizes (dots are the event-level estimates): duration excludes zero in both datasets, depth contains it in both.}
  \label{fig:durdepth}
\end{figure}

\end{document}